\documentclass[10pt,twocolumn,letterpaper]{article}

\usepackage{wacv}                    

\usepackage{multirow}
\usepackage{makecell}

\usepackage{array}
\usepackage{bm}

\newcommand{\afull}{a_{\mathrm{full}}}
\newcommand{\Ehat}{\hat{E}}
\newcommand{\Egt}{E^{*}}
\newcommand{\Ret}[1]{\mathrm{Ret}(\mathrm{#1})}
\newcommand{\SG}{\mathrm{SG}}
\newcommand{\SGgt}{\mathrm{SG}_{\mathrm{gt}}}
\newcommand{\randgt}{\mathrm{rand}_{\mathrm{gt}}}
\newcommand{\IoP}{\mathrm{IoP}}
\newcommand{\IoU}{\mathrm{IoU}}
\newcommand{\Ngc}{N_{\mathrm{gc}}}

\usepackage{fancyvrb}

\usepackage[accsupp]{axessibility} 

\definecolor{wacvblue}{rgb}{0.21,0.49,0.74}
\usepackage[pagebackref,breaklinks,colorlinks,allcolors=wacvblue]{hyperref}
\hypersetup{pdftitle={Grounding is Not Evidence: Measuring Evidence Support in Grounded Video Question Answering},pdfauthor={Kyunggyu Lee and Jiyoung Jung}}

\def\wacvPaperID{797}

\newtoggle{withappendix}
\togglefalse{withappendix}
\iftoggle{withappendix}%
  {\newcommand{\appref}[2]{App.~\ref{#1}}\newcommand{\apprefp}[2]{App.~\ref{#1}}}%
  {\newcommand{\appref}[2]{the supplementary material (Sec.~#2)}%
   \newcommand{\apprefp}[2]{supplementary Sec.~#2}}
\def\confName{WACV}
\def\confYear{2027}

\title{Grounding is Not Evidence:\\
Measuring Evidence Support in Grounded Video Question Answering}

\author{Kyunggyu Lee \qquad Jiyoung Jung$^{\dagger}$\\
University of Seoul, Republic of Korea\\
{\tt\small \{lkg, jyjung\}@uos.ac.kr}
}

\begin{document}
\renewcommand{\theHequation}{\theHsection.\arabic{equation}}
\maketitle
\iftoggle{wacvfinal}{%
  \begingroup
  \renewcommand{\thefootnote}{}
  \footnotetext[0]{$^{\dagger}$Corresponding author.}%
  \endgroup
}{}
\begin{abstract}
Video question answering models are increasingly asked to name the moment
that supports their answer, yet benchmarks score this by overlap with a human
annotation. We show that overlap tells where a model points, not whether its
answer is supported there. Across two benchmarks and several grounded video
QA models, even predictions with perfect IoP fail to reproduce the full-video
response 17--24\% of the time when the model is shown only the predicted
window. We therefore test temporal evidence support behaviorally by comparing
answer retention on the predicted window against a length-matched random
window; we call this difference Support Gain. This comparison is meaningful
only when the question permits it. We identify three conditions: priors must
not suffice, the video must matter, and an arbitrary moment must not do just
as well. On NExT-GQA, prior exclusion increases mean Support Gain by only
0.003, whereas requiring evidence specificity raises it from 0.032 to 0.124.
These conditions also guide the construction of QVH-ME, a manually verified
763-question benchmark built from annotated temporal segments in
QVHighlights. QVH-ME exhibits markedly lower temporal redundancy than
NExT-GQA and provides per-question measurability information for future work
on temporal evidence support. Dataset, code, and model outputs:
\href{https://github.com/KyungGyu-Lee/grounding-is-not-evidence}{\mbox{\footnotesize\nolinkurl{github.com/KyungGyu-Lee/grounding-is-not-evidence}}}.
\end{abstract}

\section{Introduction}
\label{sec:intro}

\begin{figure}[t]
  \centering
  \includegraphics[width=\linewidth]{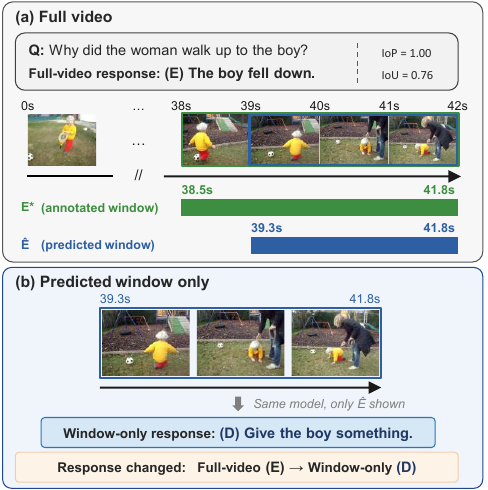}
  \caption{Example from GroundVTS on NExT-GQA. (a) uses the full video to
  obtain the model's response and predicted temporal window. (b) uses only
  the predicted window from (a) to obtain the window-only response.
  Question abbreviated for display.}
  \label{fig:teaser}
\end{figure}

\begin{table*}[t]
  \centering
  \small
  \begin{tabular}{lcclcll}
    \toprule
    & & & & & \multicolumn{2}{c}{Evidence diagnosis} \\
    \cmidrule(lr){6-7}
    Benchmark & \#Videos & \#Questions & Evidence & Blind & Target & Criterion \\
    \midrule
    TVQA+~\cite{tvqaplus}            & 4,198 & 29,383 & spatio-temp.    & --- & --- & --- \\
    ReXTime~\cite{rextime}           & ---   & 3,064  & separated temp. & --- & --- & --- \\
    MultiHop-EgoQA~\cite{multihop}   & 360   & 1,080  & multi-temp.     & --- & --- & --- \\
    DeVE-QA~\cite{deveqa}            & 10.6K & 78.3K  & temp. event     & --- & --- & --- \\
    EG-VQA~\cite{egvqa}              & 2,067 & 11,838 & temporal        & \checkmark & --- & --- \\
    \midrule
    NExT-GQA~\cite{xiao2024nextgqa}  & 1,557 & 8,911  & temporal     & \checkmark & annotation & answer correctness \\
    CG-Bench~\cite{cgbench}          & 1,219 & 12,129 & temp. clues  & \checkmark & annotation & answer correctness \\
    HERBench~\cite{herbench}         & 336   & 26,806 & multi-cue    & \checkmark & annotation & answer correctness \\
    CaST-Bench~\cite{castbench}      & 1,015 & 2,066  & ST chain     & \checkmark & annotation & answer correctness \\
    VideoZeroBench~\cite{videozerobench} & 138 & 500  & spatio-temp. & \checkmark & annotation & answer correctness \\
    \midrule
    \textbf{QVH-ME (ours)} & \textbf{751} & \textbf{763} & \textbf{temporal} & \checkmark & \textbf{prediction} & \textbf{own-answer retention} \\
    \bottomrule
  \end{tabular}
  \caption{Evidence-grounded VideoQA benchmarks, grouped by whether they
  diagnose evidence and, if so, on what. \textit{Blind}: a no-video or
  text-only test is used to remove or characterize questions answerable
  without the video. \textit{Target}: which window is manipulated.
  \textit{Criterion}: what the answer is then scored against. A dash means
  the component is not part of the reported protocol, not that the
  benchmark's questions fail the corresponding property. QVH-ME uses 751
  QVHighlights clips from 384 source videos.}
  \label{tab:benchmarks}
\end{table*}

Recent video QA models can not only answer questions about videos but also
predict temporal windows intended to support their answers. Grounded video
question answering makes this explicit by asking models to return both an
answer and a supporting temporal window. Such benchmarks typically evaluate
this window by its overlap with a human annotation. NExT-GQA's
\texttt{Acc@GQA}, for example, counts an answer as grounded when it is
correct and the predicted window reaches an intersection over prediction
(IoP) of at least 0.5~\cite{xiao2024nextgqa}.

This overlap-based evaluation measures localization: whether the predicted
window overlaps the annotated one. It does not measure whether that window
supports the model's answer. Figure~\ref{fig:teaser} shows a case where
localization and answer support disagree. The predicted window lies entirely
within the annotation and receives perfect IoP, yet the model's full-video
response is not reproduced when the model sees only that window. Across two
benchmarks and several grounded video QA models, even predictions with
perfect IoP fail to reproduce the full-video answer 17--24\% of the time.
Overlap tells where the model points, not whether its answer is supported
there.

We therefore test temporal evidence support behaviorally. We record the
model's full-video response and then re-run the model on its predicted
window and on a length-matched random window. The difference in answer
retention between these two conditions is Support Gain.

This comparison is not informative for every question. If priors suffice,
the video does not improve answerability, or an arbitrary moment works just
as well, a low Support Gain does not uniquely indicate weak support from the
predicted window. We therefore identify three conditions: priors must not
suffice, the video must matter, and an arbitrary moment must not do just as
well. On NExT-GQA, mean Support Gain moves from 0.023 overall to 0.032 under
the first two conditions, but rises to 0.124 under all three.

We use these conditions as design principles for QVH-ME, a 763-question
benchmark built from annotated temporal segments in QVHighlights and manually
verified against those segments. Among questions where the video matters,
QVH-ME has lower median temporal redundancy than NExT-GQA (0.40 vs.\ 0.93),
with a larger share of questions satisfying the third condition. Rather than
filtering the benchmark to a fixed measurability level, we release every
question with its measurability information.

\noindent\textbf{Our main contributions are summarized as follows:}
\begin{itemize}
  \item We introduce \textbf{Support Gain}, a behavioral measure of temporal
  evidence support that compares answer retention on a model's predicted
  window against a length-matched random control. We show that temporal
  overlap alone does not establish answer support.
  \item We identify three necessary conditions for interpreting temporal
  evidence support---prior exclusion, video dependence, and evidence
  specificity---and show that controlling temporal redundancy changes
  Support Gain far more than the first condition alone.
  \item We release QVH-ME, a manually verified 763-question benchmark with
  lower temporal redundancy than NExT-GQA and per-question
  measurability flags.
\end{itemize}

\begin{figure*}[t]
  \centering
  \includegraphics[width=\textwidth]{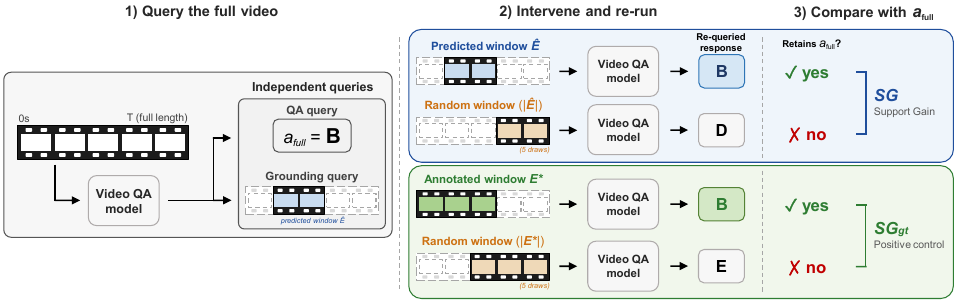}
  \caption{\textbf{Evidence-support evaluation protocol.} The model is
  queried separately to produce its full-video response and predicted
  temporal window. It is then re-queried on the predicted window and a
  length-matched random window. The same procedure is repeated with the
  annotated window and its length-matched random window. The resulting
  responses are compared with the full-video response.}
  \label{fig:protocol}
\end{figure*}

\section{Related Work}
\label{sec:related}

\paragraph{Grounded VideoQA.}
Grounded VideoQA extends answer evaluation with explicit evidence
annotations. TVQA+ evaluates question answering together with temporal and
spatial grounding~\cite{tvqaplus}, while NExT-GQA combines answer
correctness with temporal localization in Acc@GQA~\cite{xiao2024nextgqa}.
Later benchmarks extend grounding to more complex temporal evidence
structures~\cite{rextime,multihop,deveqa}. More recently, EG-VQA reports a
discrepancy between answer correctness and evidence
localization~\cite{egvqa}. These works make localization part
of VideoQA evaluation, but localization quality does not by itself measure
behavioral support.

\paragraph{Evidence diagnostics.}
Several benchmarks go beyond localization by manipulating annotated evidence
and observing answer behavior (Tab.~\ref{tab:benchmarks}). NExT-GQA tests
inputs selected from inside or outside the annotated
segment~\cite{xiao2024nextgqa}. CG-Bench and HERBench filter questions
solvable from text alone and evaluate models with annotated
evidence~\cite{herbench,cgbench}. Other benchmarks provide annotated
evidence as hints~\cite{videozerobench}, or mask annotated evidence during
construction and discard questions that remain
answerable~\cite{castbench}. These diagnostics act primarily on human annotations and
evaluate the resulting answer for correctness. Our target and criterion are
different: Support Gain re-runs the evaluated model on its own predicted
window and measures retention of its full-video answer relative to a
length-matched random window.

\paragraph{Faithfulness and video shortcuts.}
Our approach is related to intervention-based faithfulness evaluation.
ERASER tests textual rationales by retaining or removing
them~\cite{eraser}, while EVICT re-queries a VLM after masking its cited
image region~\cite{evict}. Attention- and uncertainty-based explanations
for image VQA~\cite{patro2018differential,patro2019ucam} describe where a
model looks; our intervention instead tests whether the located window
behaviorally sustains the answer. Video adds a temporal confound: an arbitrary
window may preserve the answer on its own, so retention on the predicted
window alone does not establish distinctive support. Prior work also
documents language and atemporal visual shortcuts in video
benchmarks~\cite{buch2022revisiting,vbenchcomp}. These observations motivate
our length-matched random control and the C1--C3 conditions
(Sec.~\ref{sec:measurability}) for deciding when temporal support is measurable.

\section{Measuring Evidence Support}
\label{sec:method}

\subsection{Support Gain}
\label{sec:sg}

We measure temporal evidence support behaviorally by testing whether the
predicted window sustains the model's full-video response. Given a video
$V$ and question $q$, we query the model separately for its full-video
response $\afull$ and predicted temporal window $\Ehat$
(Fig.~\ref{fig:protocol}). The grounding query does not receive $\afull$,
so $\Ehat$ is not conditioned on the model's response. We then re-query the
same model using only $\Ehat$ and each of five random windows matched to
$|\Ehat|$. For each question, $\Ret{pred}$ is 1 if the predicted-window
response matches $\afull$ and 0 otherwise, while $\Ret{rand}$ is the
fraction of the five random-window responses that match $\afull$. Support
Gain is
\begin{equation}
  \SG = \Ret{pred} - \Ret{rand}.
  \label{eq:sg}
\end{equation}
We additionally report $\Ret{none}$, retention with no video, as a
diagnostic; it is not part of Support Gain.

\paragraph{Reference response.}
We use the model's full-video response $\afull$, rather than the
ground-truth answer, as the reference. Scoring the re-queried responses
against the ground-truth answer would mix answer correctness with support
from the predicted window. Support Gain is a behavioral measure of support,
not a reconstruction of how the response was produced during the original
forward pass.

\paragraph{Random control.}
Retention on the predicted window alone does not show that the window
provides distinctive support: an arbitrary window may sustain the
full-video response just as well. Matching each random window's duration to
$|\Ehat|$ prevents wider predictions from gaining an advantage in Support
Gain simply by containing more of the video. Random windows are matched to
$|\Ehat|$ and sampled to limit overlap with both the predicted window
$\Ehat$ and the annotated window $\Egt$ ($\IoP < 0.2$ when feasible). Five draws are
used; the variation they introduce is small relative to variation across
questions. Sampling details and the draw analysis are given in
\appref{app:sampling}{E}.

\subsection{Positive control}
\label{sec:positive}

We use the annotated window as a positive control: a low Support Gain could
otherwise reflect either little measurable support from the predicted window
or a model whose response changes little when the temporal input is
changed. We repeat the protocol with $\Egt$ in place of $\Ehat$
(Fig.~\ref{fig:protocol}). Here, $\Ret{gt}$ indicates whether the response
from $\Egt$ matches $\afull$, while $\mathrm{Ret}(\randgt)$ is computed from
five random windows matched to $|\Egt|$:
\begin{equation}
  \SGgt = \Ret{gt} - \mathrm{Ret}(\randgt).
  \label{eq:sggt}
\end{equation}
A positive $\SGgt$ indicates that the annotated window provides measurable
support under this intervention.

\section{Measurability Conditions}
\label{sec:measurability}

\begin{table}[t]
  \centering
  \small
  \setlength{\tabcolsep}{3pt}
  \begin{tabular}{clp{0.60\linewidth}}
    \toprule
    Cond. & Criterion & Interpretation \\
    \midrule
    C1 & $b < 1$ & Not all reference models answer blindly \\
    C2 & $u - b \geq \tfrac{1}{3}$ & Full video improves answerability \\
    C3 & $\rho \leq 0.4$ & Random windows recover $\leq 40\%$ of the gain \\
    \bottomrule
  \end{tabular}
  \caption{Measurability conditions for interpreting Support Gain.}
  \label{tab:conditions}
\end{table}

\begin{table}[t]
  \centering
  \small
  \begin{tabular}{lrrrr}
    \toprule
    & \multicolumn{2}{c}{NExT-GQA} & \multicolumn{2}{c}{QVH-ME} \\
    \cmidrule(lr){2-3} \cmidrule(lr){4-5}
    Question set & $N$ & \% & $N$ & \% \\
    \midrule
    All questions              & 2,268 & 100.0 & 763 & 100.0 \\
    + C1 prior-exclusion       & 1,526 & 67.3  & 560 & 73.4 \\
    + C2 answerability         & 1,116 & 49.2  & 427 & 56.0 \\
    + C3 evidence-specificity  & 248   & 10.9  & 241 & 31.6 \\
    \bottomrule
  \end{tabular}
  \caption{Measurability funnel. Rows are nested. Under the same
  $\rho \leq 0.4$ criterion, 31.6\% of QVH-ME and 10.9\% of NExT-GQA
  satisfy all three conditions.}
  \label{tab:funnel}
\end{table}

Support Gain is interpretable only when the question leaves room for the
predicted window to provide distinctive support. We identify three
conditions (Tab.~\ref{tab:conditions}): priors must not suffice (C1), the
full video must improve answerability (C2), and an arbitrary window must not
recover much of that gain (C3). Violating any of them leaves an alternative
explanation for a low Support Gain.

\paragraph{Reference baselines.}
Each question is characterized using three open-source reference
models~\cite{qwen25vl,internvl25,videollama2}. Using several models reduces
dependence on any single one, and none is specialized for temporal
grounding, so the conditions are not defined by that capability. Using
these models, we define $b$ as the fraction answering correctly from the
question alone, $u$ as the fraction answering correctly from the full
video, and $r$ as their mean correctness over five random windows matched
to $|\Egt|$ and sampled away from the annotated window. Unlike the
retention quantities in Sec.~\ref{sec:sg}, which measure whether re-queried
responses match the full-video response, these baselines are scored against
the ground-truth answer and characterize the question without using the
predicted window of the model under evaluation. The first two conditions
are
\begin{equation}
  \mathrm{C1}: b < 1, \qquad \mathrm{C2}: u - b \geq \frac{1}{3}.
  \label{eq:c1c2}
\end{equation}
C1 excludes questions answered blindly by all three reference models, while
C2 requires at least one additional reference model to answer correctly
with the full video.

\paragraph{Evidence specificity.}
The third condition measures the fraction of the full-video gain recovered
by random windows:
\begin{equation}
  \rho = \frac{r - b}{u - b}, \qquad \mathrm{C3}: \rho \leq 0.4.
  \label{eq:rho}
\end{equation}
At $\rho = 1$, random windows recover the entire full-video gain; at
$\rho = 0$, they provide no gain beyond the question-only baseline. Because
$\rho$ normalizes by $u - b$, it is defined only on questions satisfying
C2. Finite baseline estimates can place $\rho$ outside $[0, 1]$; we leave
these values unclipped and summarize the distribution by its median.

\paragraph{Evaluation sets.}
The conditions are nested, yielding progressively smaller sets
(Tab.~\ref{tab:funnel}). We report C2 (the broader video-dependent regime)
and C3 (evidence-specific questions) separately throughout.

\section{QVH-ME}
\label{sec:qvhme}

\begin{figure*}[t]
  \centering
  \includegraphics[width=\textwidth]{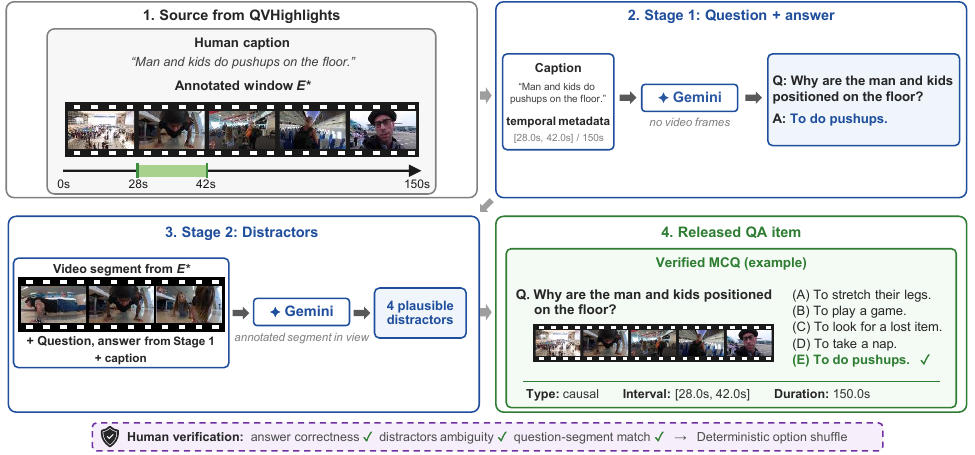}
  \caption{\textbf{Construction of QVH-ME.} Stage 1 generates a question and
  answer from the human caption and temporal metadata without video frames.
  Stage 2 uses the annotated segment $\Egt$ together with the Stage 1
  output to generate four plausible distractors.}
  \label{fig:pipeline}
\end{figure*}

Read as a specification rather than a filter, the three conditions guide our
benchmark construction. We use them to build QVH-ME
(QVHighlights--Measuring Evidence), a 763-question multiple-choice benchmark
manually verified for consistency with its annotated temporal evidence.
QVH-ME is publicly released with its per-question measurability
flags.\footnote{\url{https://huggingface.co/datasets/kyunggyu-lee/QVH-ME},
CC BY-NC-SA 4.0. Code and stored model outputs are linked from the
abstract.}

\subsection{Source selection}
\label{sec:source}

C3 (Tab.~\ref{tab:conditions}) is easier to satisfy when the annotated
segment covers only a small fraction of the clip. An arbitrary window is
then less likely to be sufficient for answering a question written about
that segment.

QVHighlights provides this structure~\cite{lei2021qvhighlights}. Its
validation split contains 150-second clips with annotated moments
describing when an event occurs, typically over a short interval. These
annotations provide $\Egt$ without requiring new temporal labeling; what
is missing is a question. We use only the validation split because the evaluated
models may have seen the training split during pre-training.

\paragraph{Source pool.}
Of 1,550 QVHighlights validation queries, 790 contain a single annotated
segment shorter than 45 seconds, and we use all 790. The remaining 760 have
either a longer segment (230), where the intervention is less distinct from
the full video, or multiple disjoint segments (530), which our single-window
intervention does not handle.

\subsection{Construction}
\label{sec:construction}

QVH-ME is generated in two stages (Fig.~\ref{fig:pipeline}), both using
\texttt{gemini-3.1-pro-preview}.

\paragraph{Stage 1: Question and answer.}
The generator receives only text: the human caption, clip duration, and
annotated interval. It produces one question, its labeled answer, and a
question type (causal or temporal); the four distractors are added in
Stage 2. No video frames are shown at this stage, so the labeled answer is
tied to the human-written caption rather than to the generator's visual
interpretation.

\paragraph{Stage 2: Distractors.}
The generator receives the caption and the Stage 1 question and answer,
together with the video segment from $\Egt$ sampled at two
frames per second. The interval and clip duration are not provided as text
at this stage; instead, the video itself is trimmed to the annotated window.
The generator produces four distractors that are plausible within the scene
but incorrect for the annotated segment, with similar length and
specificity to the labeled answer.

Answer positions are assigned by a deterministic per-question shuffle rather
than requested from the generator.

\begin{figure}[t]
  \centering
  \includegraphics[width=\linewidth]{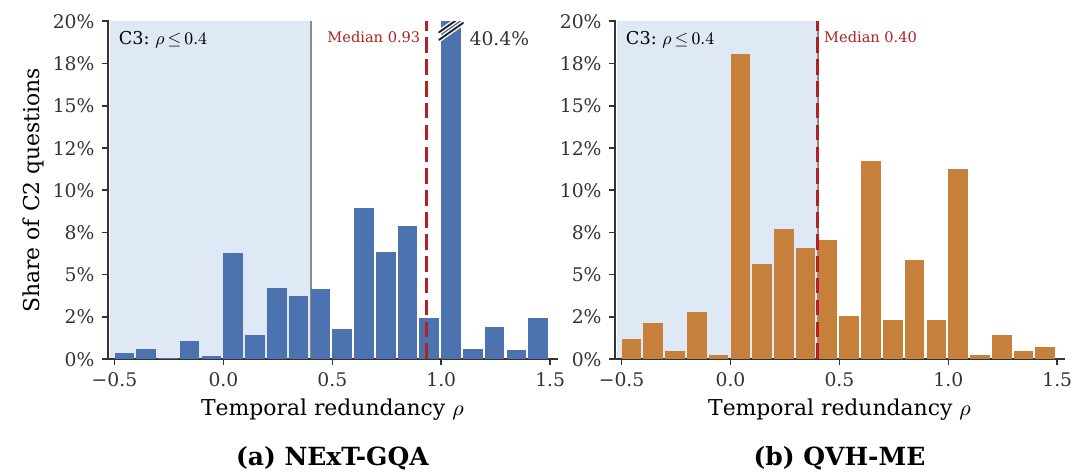}
  \caption{\textbf{Temporal redundancy.} Because $\rho$ is defined only when
  the full video improves answerability (C2), the histograms show its
  distribution over C2 questions. Shading marks C3 ($\rho \leq 0.4$), and
  dashed lines indicate the median. The NExT-GQA peak near $\rho = 1$ is
  clipped for readability, with its full height annotated.}
  \label{fig:rho}
\end{figure}

\begin{table}[!t]
  \centering
  \small
  \begin{tabular}{lr}
    \toprule
    Statistic & QVH-ME \\
    \midrule
    Questions / clips / source videos        & 763 / 751 / 384 \\
    Source pool / released questions         & 790 / 763 \\
    Revised / discarded during verification  & 160 / 20 \\
    Annotated segment $|\Egt|$, mean         & 24.9\,s \\
    Clip duration, mean / median             & 149.74 / 150.0\,s \\
    $|\Egt|/T$, mean / max                   & 16.6\% / 29.3\% \\
    Answer-position balance                  & $\chi^2 = 5.4$ (5 cells) \\
    \bottomrule
  \end{tabular}
  \caption{Basic statistics of the released QVH-ME benchmark. The annotated
  interval occupies a small fraction of each clip, and the deterministic
  shuffle keeps answer positions balanced.}
  \label{tab:stats}
\end{table}

\begin{table*}[t]
  \centering
  \small
  \begin{tabular*}{\textwidth}{@{\extracolsep{\fill}}lrrrrrr@{}}
    \toprule
    & C2 & \multicolumn{5}{c}{C3} \\
    \cmidrule(lr){2-2} \cmidrule(lr){3-7}
    Model & SG & $\Ret{none}$ & $\Ret{rand}$ & $\Ret{pred}$ & SG & $\SGgt$ \\
    \midrule
    \textit{NExT-GQA} \\
    Qwen2.5-VL$^{*}$          & +.086 & .367 & .427 & .722 & +.294 & +.455 \\
    VideoMind$^{\ddagger}$    & +.029 & .536 & .596 & .726 & +.130 & +.182 \\
    Grounded-VideoLLM         & +.024 & .456 & .644 & .770 & +.127 & +.231 \\
    GroundVTS                 & +.023 & .492 & .552 & .613 & +.061 & +.172 \\
    VTimeLLM$^{\dagger}$      & $-$.001 & .698 & .877 & .883 & +.006 & +.009 \\
    \midrule
    \textit{QVH-ME} \\
    VideoChat-R1              & +.358 & .303 & .279 & .784 & +.505 & +.642 \\
    Qwen2.5-VL$^{*}$          & +.328 & .303 & .293 & .747 & +.454 & +.647 \\
    Grounded-VideoLLM         & +.180 & .290 & .363 & .593 & +.230 & +.381 \\
    VideoMind$^{\ddagger}$    & +.169 & .427 & .428 & .614 & +.186 & +.291 \\
    GroundVTS                 & +.090 & .452 & .346 & .469 & +.123 & +.400 \\
    TimeChat$^{\dagger}$      & +.006 & .535 & .568 & .581 & +.013 & +.008 \\
    VTimeLLM$^{\dagger}$      & $-$.006 & .876 & .909 & .884 & $-$.025 & $-$.045 \\
    \bottomrule
  \end{tabular*}
  \caption{Primary model-level results. The C2 column gives Support Gain on
  the broader video-dependent set; C3 shows the full retention decomposition
  on the evidence-specific subset. $\SGgt$ is the annotated-window positive
  control. $^{*}$Qwen2.5-VL also participates in the reference ensemble;
  see \appref{app:analyses}{A} for leave-one-reference-model-out
  sensitivity. $^{\dagger}$The positive-control interval does not lie above
  zero, so Support Gain is not interpreted for these models. $^{\ddagger}$VideoMind's
  released answerer uses the base model weights,
  and its $\Ret{none}$ uses a 0.2\,s video sliver.}
  \label{tab:models}
\end{table*}

\subsection{Verification}
\label{sec:verification}

Of the 790 source items, five returned empty generator responses and two
were removed for sexual content, leaving 783 for manual verification. Each
item was reviewed with access to both the annotated segment and the full
video. We checked that the labeled answer was correct, that no distractor
was also correct, and whether the question and options remained focused on
the annotated segment rather than on cues elsewhere in the video.

\paragraph{Revisions.}
Of the 783 items, 20 were discarded and 160 were revised, leaving 763
questions (Tab.~\ref{tab:stats}). Revisions corrected invalid or ambiguous options and improved
alignment between the question, choices, and annotated segment where
necessary.

\subsection{Measurability profile}
\label{sec:profile}

QVH-ME has lower temporal redundancy than NExT-GQA. Because $\rho$ is
defined on C2, Fig.~\ref{fig:rho} compares its distribution over C2
questions. Median $\rho$ is 0.40 on QVH-ME versus 0.93 on NExT-GQA, and
56.4\% of QVH-ME C2 questions satisfy C3 compared with 22.2\% on NExT-GQA.
Over all questions, these are 31.6\% and 10.9\% (Tab.~\ref{tab:funnel}).

\section{Experiments}
\label{sec:experiments}

\subsection{Setup and main results}
\label{sec:setup}

We evaluate five grounding models on NExT-GQA (2,268 questions, $\sim$40s
videos) and seven on QVH-ME (763 questions, 150s
videos)~\cite{qwen25vl,groundvts,vtime,videochatr1,videomind,timechat,groundedvideollm}.
Measurability is characterized by the three reference models in
Sec.~\ref{sec:measurability}. Qwen2.5-VL also participates in this
reference ensemble while serving as an evaluated grounding model. Removing
it from the reference set changes the exact C3 composition and attenuates
the NExT-GQA C3 mean SG from .124 to .088, but preserves the main C1--C3
trend and the broad model-level pattern (\apprefp{app:analyses}{A}).
Table~\ref{tab:models} reports per-model C2 Support Gain and the full
retention decomposition on C3; Tab.~\ref{tab:ablation} shows the
aggregate from the full set through C1--C3.

All interventions use greedy decoding, each model's standard frame
sampling, and five deterministic random draws per question. Confidence
intervals are bootstrap percentiles over questions ($B = 5000$);
further implementation details are in \apprefp{app:repro}{B}.

Table~\ref{tab:models} gives the primary model-level results. For models
with a measurable positive control, the predicted window retains the
full-video response more often than the matched random window, but the
margin varies substantially across models and benchmarks. QVH-ME produces
larger Support Gain for most models, consistent with its lower temporal
redundancy (Fig.~\ref{fig:rho}).

\begin{table}[t]
  \centering
  \small
  \begin{tabular}{lrr}
    \toprule
    Question set & NExT-GQA & QVH-ME \\
    \midrule
    \textit{Mean Support Gain} \\
    All questions              & .023 & .125 \\
    + C1 prior-exclusion       & .026 & .144 \\
    + C2 answerability         & .032 & .161 \\
    + C3 evidence-specificity  & .124 & .212 \\
    \midrule
    \textit{Positive control} \\
    C2 $\mathrm{Ret}(\randgt)$   & .767 & .553 \\
    \quad $\Ret{gt}$             & .833 & .795 \\
    \quad $\SGgt$                & .066 & .242 \\
    C3 $\mathrm{Ret}(\randgt)$   & .563 & .438 \\
    \quad $\Ret{gt}$             & .772 & .769 \\
    \quad $\SGgt$                & .210 & .332 \\
    \bottomrule
  \end{tabular}
  \caption{Effect of the measurability conditions. Upper block: mean
  Support Gain over the nested sets. Lower block: the annotated-window
  positive control on C2 and C3. Means are unweighted over all evaluated
  models, $^{\dagger}$ included.}
  \label{tab:ablation}
\end{table}

\begin{table}[t]
  \centering
  \scriptsize
  \setlength{\tabcolsep}{3pt}
  \begin{tabular}{lrrrrrr}
    \toprule
    & \multicolumn{3}{c}{NExT-GQA} & \multicolumn{3}{c}{QVH-ME} \\
    \cmidrule(lr){2-4} \cmidrule(lr){5-7}
    & All & C2 & C3 & All & C2 & C3 \\
    \midrule
    \textit{Perfect-IoP predictions} \\
    $\IoP = 1$ predictions ($N$) & 1,012 & 530 & 120 & 1,306 & 701 & 395 \\
    \quad response not reproduced & 17.1\% & 19.2\% & 33.3\% & 23.7\% & 24.7\% & 26.3\% \\
    \quad no gain over random     & 77.5\% & 72.1\% & 65.0\% & 51.8\% & 45.1\% & 40.0\% \\
    \midrule
    \textit{Overlap--support association} \\
    Spearman(IoP, SG) & .059 & .082 & .144 & .213 & .260 & .323 \\
    \bottomrule
  \end{tabular}
  \caption{Overlap does not guarantee support. Predictions fully contained
  in the annotation ($\IoP = 1$; computed as $\IoP \geq .999$)
  can fail to reproduce the full-video response or gain
  nothing over a matched random window, and question-level IoP--Support
  Gain correlations remain limited on every set.}
  \label{tab:audit}
\end{table}

\paragraph{Low Support Gain has different causes.}
VTimeLLM and TimeChat are trained for temporal localization, yet their
annotated-window positive controls provide little measurable contrast under
our intervention. Their near-zero Support Gain therefore cannot be
interpreted as weak support from the predicted window. GroundVTS shows a
different pattern: its positive control is measurable, while its Support
Gain remains comparatively small. This may reflect a mismatch between its
localization-oriented design and our response-retention intervention. These
cases illustrate that temporal localization and behavioral support are
related but distinct capabilities.

\paragraph{Localization gains need not translate to support gains.}
VideoChat-R1 applies reinforcement fine-tuning to Qwen2.5-VL for
spatio-temporal perception, with strong gains in temporal grounding. On
QVH-ME, it likewise improves R@1 at $\IoU \geq 0.5$ (the share of
predictions whose intersection over union with the annotation reaches 0.5) over Qwen2.5-VL
(.609 vs.\ .494), while their Support Gains are much closer (.358 vs.\ .328 on
C2). The paired SG difference is .030 with a 95\% confidence interval of
$[-.015, .075]$. Thus, improved temporal localization does not necessarily
produce a commensurate increase in behavioral support. We exclude
VideoChat-R1 from NExT-GQA because its reported training data includes the
validation split used here.

\begin{figure}[t]
  \centering
  \includegraphics[width=\linewidth]{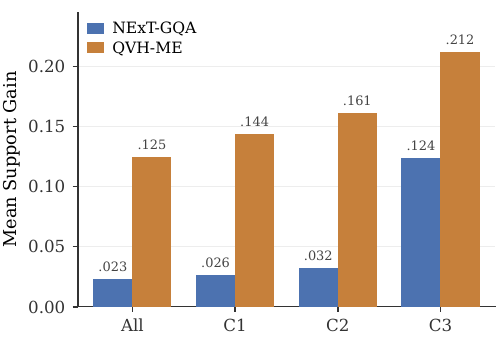}
  \caption{\textbf{Support Gain across measurability conditions.}
  NExT-GQA changes little through C2 but rises sharply under C3, whereas
  QVH-ME changes more gradually.}
  \label{fig:conditions}
\end{figure}

\subsection{Effect of the measurability conditions}
\label{sec:effect}

The conditions change Support Gain unevenly (Tab.~\ref{tab:ablation};
Fig.~\ref{fig:conditions}). On NExT-GQA, prior exclusion and video
answerability change the mean only slightly, from .023 to .026 and .032,
before evidence specificity raises it to .124. QVH-ME follows a smoother
progression (.125 $\rightarrow$ .144 $\rightarrow$ .161 $\rightarrow$
.212), consistent with its lower temporal redundancy.

The positive control shows the same effect (Tab.~\ref{tab:ablation}). On
NExT-GQA, $\SGgt$ rises from .066 on C2 to .210 on C3, driven mainly by the
matched random control: $\mathrm{Ret}(\randgt)$ falls from .767 to .563
while $\Ret{gt}$ changes only from .833 to .772; QVH-ME shows the same
pattern more moderately (.553 $\rightarrow$ .438 vs.\ .795 $\rightarrow$
.769). Evidence specificity thus sharpens the contrast between
annotated and arbitrary evidence rather than making the annotation
more sufficient.

This pattern does not hinge on the thresholds: sweeping the C3 cut over
$[0.2, 0.6]$ and the C2 cut over $\{1/3, 2/3\}$ keeps mean C3 Support Gain
above its C2 value, keeps QVH-ME's C3 share larger and its C3
median $\rho$ no higher, and leaves the per-model ordering essentially unchanged
(Spearman $\geq .90$; \apprefp{app:analyses}{A}).

\subsection{Localization does not imply support}
\label{sec:overlap}

Temporal overlap and behavioral support remain distinct
(Tab.~\ref{tab:audit}). Even when the prediction lies entirely inside the
annotation ($\IoP = 1$), the full-video response is not reproduced in
19.2\% of NExT-GQA C2 cases and 24.7\% of QVH-ME C2 cases. The discrepancy
persists on C3 (33.3\% and 26.3\%), and many perfect-IoP predictions
provide no advantage over the matched random control.

\begin{table}[t]
  \centering
  \small
  \setlength{\tabcolsep}{4.5pt}
  \begin{tabular}{lrrrr}
    \toprule
    Model & $\Ngc$ & $\SG > 0$ & $\SG = 0$ & $\SG < 0$ \\
    \midrule
    \textit{NExT-GQA, C3} \\
    Qwen2.5-VL              & 100 & .680 & .240 & .080 \\
    VideoMind$^{\ddagger}$  & 57  & .596 & .316 & .088 \\
    Grounded-VideoLLM       & 50  & .520 & .440 & .040 \\
    GroundVTS               & 52  & .481 & .269 & .250 \\
    \midrule
    \textit{QVH-ME, C3} \\
    VideoChat-R1            & 160 & .863 & .100 & .037 \\
    Grounded-VideoLLM       & 97  & .804 & .134 & .062 \\
    Qwen2.5-VL              & 159 & .799 & .126 & .075 \\
    VideoMind$^{\ddagger}$  & 112 & .786 & .161 & .054 \\
    GroundVTS               & 61  & .639 & .295 & .066 \\
    \bottomrule
  \end{tabular}
  \caption{Support among conventionally grounded-correct answers (correct
  response and $\IoP \geq 0.5$) on C3; entries are shares of $\Ngc$. Models
  with an unmeasurable positive control are omitted; the C2 breakdown is in
  \apprefp{app:analyses}{A}. $^{\ddagger}$As in Tab.~\ref{tab:models}.}
  \label{tab:gc}
\end{table}

\paragraph{Overlap is only modestly associated with support.}
At the question level, correlations between IoP and Support Gain remain
limited (Tab.~\ref{tab:audit}); IoU behaves the same, with pooled
Spearman correlations of .091--.344 across benchmarks and
C2/C3 (\apprefp{app:analyses}{A}). Excluding model--dataset pairs whose annotated-window positive
control is not measurable changes these correlations by at most .027.
Even among
predictions with $\IoU \geq .9$, 11.6\% on NExT-GQA and 14.3\% on QVH-ME
C2 fail to reproduce the full-video response. Additional overlap and
aggregation-level analyses appear in \apprefp{app:analyses}{A}.

\paragraph{Grounded-correct answers.}
Conventional grounding correctness does not guarantee measurable support
even on the evidence-specific C3 set (Tab.~\ref{tab:gc}). Among models
whose positive control is measurable, 32--52\% of grounded-correct answers
on NExT-GQA and 14--36\% on QVH-ME have $\SG \leq 0$. Most are $\SG = 0$,
where the predicted and random windows are indistinguishable in retention;
$\SG < 0$ cases remain a smaller but nonzero subset.

Because Support Gain scores retention of $\afull$ rather than
correctness, a confidently retained incorrect response could count as
supported. Conditioning on whether $\afull$ is correct shows that such
cases contribute little: across all 24 (model, set) cells, Support Gain
is carried by correct full-video responses
($\SG_{\mathrm{correct}} - \SG_{\mathrm{incorrect}}$ median $+.196$, CI
excluding zero in 19 of 24 cells and in 11 of 12 C3 cells), while on the
incorrect subset it sits near zero (median $-.017$; no cell has a CI above
zero; \apprefp{app:analyses}{A}).

Predicted-window length does not explain the pattern, and negative-SG
cases persist after controlling for redundancy, localization quality, and
window length (\apprefp{app:analyses}{A}).

\paragraph{C3 does not eliminate all random-window support.}
C3 is defined by the reference models, not by the evaluated model. A
stricter diagnostic requiring $\Ret{none} = 0$ and $\Ret{rand} \geq 0.6$
still holds in 19.0\% of model--question cases on NExT-GQA and 11.6\% on
QVH-ME (\apprefp{app:analyses}{A}).

\section{Limitations}
\label{sec:limitations}

\paragraph{What the intervention measures.}
Showing a model only a window changes more than the evidence it contains:
temporal context, frame density, and positional layout change as well.
Support Gain therefore measures behavioral support---whether the predicted
window sustains the full-video response better than a length-matched
alternative---and not whether that window entered the original forward
pass. The length-matched control removes the effect of window size but not
of cropping itself. For one model on QVH-ME C3, presenting the same
windows differently---blacking out the rest of the full-length input
instead of cropping, or widening the crop by 5\,s on each side---leaves
Support Gain within .05 of the reported value (\apprefp{app:analyses}{A}),
but we have not verified this for every model. The single-window design
also omits evidence spread over disjoint moments.

\paragraph{Model-side measurability.}
Support Gain also requires the evaluated model to respond to temporal
interventions at all. For VTimeLLM and TimeChat, the 95\% interval on
$\SGgt$ does not lie above zero on any set (C3: VTimeLLM
$+.009\,[-.033, +.050]$ on NExT-GQA and $-.045\,[-.092, +.002]$ on QVH-ME, TimeChat
$+.008\,[-.069, +.086]$; all cells in \apprefp{app:analyses}{A}), so
their near-zero Support Gain cannot be read as weak support; we mark these
models rather than rank them.

\paragraph{Scale and verification.}
QVH-ME contains 763 questions, of which 241 satisfy all three conditions;
the evidence-specific analyses rest on this subset, and the full set is
released with per-question flags rather than filtered. All 783 candidates
were reviewed by a single annotator (160 revised, 20 discarded), so we do
not report inter-annotator agreement, and the LLM-generated questions and
distractors may retain artifacts that verification did not remove.

\section{Conclusion}
\label{sec:conclusion}

Temporal overlap identifies where a model points, but does not establish
that its response is supported there: even predictions with perfect IoP
fail to reproduce the full-video response 17--24\% of the time, and better
localization need not imply stronger behavioral support. Support Gain and
its measurability conditions complement rather than replace localization
and accuracy metrics. Built on the same conditions, QVH-ME offers a
763-question benchmark with substantially lower temporal redundancy than
NExT-GQA (median $\rho$ 0.40 vs.\ 0.93) and per-question measurability
flags for temporal evidence evaluation.

\iftoggle{wacvfinal}{%
\section*{Acknowledgments}
This research was supported by the National Research Foundation of
Korea (NRF) grant funded by the Korea government (MSIT) for Kyunggyu Lee
(RS-2022-NR068754) and for Jiyoung Jung (RS-2025-24523036).
}{}

{
    \small
    \bibliographystyle{ieeenat_fullname}
    \bibliography{main}
}

\iftoggle{withappendix}{%
\clearpage
\appendix
\section{Additional Analyses}
\label{app:analyses}

\paragraph{Full per-model diagnostics.}
Table~\ref{tab:full} expands the compact main-paper model table with the
retention components, bootstrap intervals, and the annotated-window
positive control. Support Gain is omitted for InternVL2.5 and VideoLLaMA2
because they are not evaluated as grounding models. Qwen2.5-VL serves both
as a reference and an evaluated grounding model; sensitivity to this dual
role is examined below.

\paragraph{Additional overlap checks.}
Table~\ref{tab:overlap} gives the similar-IoP pair analysis and IoP-bin
breakdown omitted from the compact main-paper table. Retention does not
increase monotonically with IoP, and matching predictions by IoP provides
only a small advantage over random pairing.

Aggregation level does not change this interpretation. On C2, the per-model
Spearman correlation between mean IoU and mean Support Gain is .600 on
NExT-GQA ($n = 5$) and .857 on QVH-ME ($n = 7$); these values capture
between-model variation and should not be read as evidence that a
higher-overlap prediction is more supportive for a given model and
question.

\paragraph{IoU--Support Gain robustness.}
The question-level association remains similar when IoU is used in place of
IoP and when model--dataset pairs without a measurable positive control are
excluded. With all evaluated grounding models, pooled Spearman(IoU, SG) is
.091/.166 on NExT-GQA C2/C3 and .283/.344 on QVH-ME C2/C3. Restricting to
measurable positive controls gives .099/.193 and .279/.339, respectively.
Leave-one-model-out estimates vary only modestly and do not change the
qualitative conclusion.

\paragraph{Grounded-correct answers.}
The main paper reports the evidence-specific C3 breakdown. For
completeness, Table~\ref{tab:gc_c2} reports the broader C2 set, including
models whose annotated-window positive control is not measurable.

\paragraph{Residual random-window support.}
C3 is a question-level evidence-specificity condition defined by the
reference models; it does not guarantee that every evaluated model will
distinguish its prediction from arbitrary windows. We therefore examine a
stricter diagnostic that additionally requires $\Ret{none} = 0$ and
$\Ret{rand} \geq 0.6$. The model--question rate is 19.0\% on NExT-GQA and
11.6\% on QVH-ME. At the question level, the diagnostic occurs for at least
one model on 60.5\%/49.4\% of C3 questions and for at least two models on
24.2\%/19.5\%.

\begin{center}
  \small
  \begin{tabular}{lrr}
    \toprule
    & NExT-GQA & QVH-ME \\
    \midrule
    Model--question cases      & 19.0\% & 11.6\% \\
    Questions, $\geq 1$ model  & 60.5\% & 49.4\% \\
    Questions, $\geq 2$ models & 24.2\% & 19.5\% \\
    Questions, $\geq 3$ models & 8.1\%  & 10.0\% \\
    \bottomrule
  \end{tabular}
\end{center}

Restricting to model--dataset pairs with measurable positive controls
changes the model--question rates only to 18.0\% and 11.0\%. Varying the
random-retention threshold from .4 to .8 changes the magnitude
monotonically but leaves the qualitative pattern unchanged.

\paragraph{Negative Support Gain.}
Predictions with $\SG < 0$ retain the full-video response less often than a
matched random window. They remain a minority of grounded-correct answers
and persist after controlling for redundancy, localization quality, and
window length. Because the grounding query never receives $\afull$, this
pattern should not be interpreted as a claim about the model's internal
computation.

\paragraph{Window length.}
The random control matches predicted duration exactly, so length enters
both terms of Support Gain. Within-model correlations between predicted
length and Support Gain range from $-.07$ to $+.20$, and predictions
shorter than one second are rare (0--3\%). Predictions spanning more than
90\% of the video are also rare, except for Grounded-VideoLLM on NExT-GQA
(22.7\%); its Support Gain should therefore be read alongside $\Ret{rand}$.

\paragraph{Reference-model sensitivity.}
Qwen2.5-VL has a dual role: it contributes to the reference baselines used
to define C1--C3 and is also evaluated as a grounding model. We therefore
recompute the conditions after removing each reference model in turn. With
two references, C2 retains the same semantic criterion---at least one
additional reference model becomes correct---and thus uses
$u - b \geq 1/2$.

The main conclusions are stable to these changes. QVH-ME retains lower
median redundancy and a larger C3 share than NExT-GQA under every
leave-one-out ensemble. On NExT-GQA, removing Qwen2.5-VL has the largest
effect: the C3 set decreases from 248 to 197 questions and mean Support
Gain from .124 to .088. Nevertheless, the sharp increase from C1/C2 to C3
and the broad model-level pattern is preserved. Qwen2.5-VL itself also
remains positive on sets defined without its reference outputs (C3
$\SG = .187$, 95\% CI $[.108, .264]$ on NExT-GQA; $= .412$, $[.337, .489]$
on QVH-ME).

\begin{table*}[t]
  \centering
  \scriptsize
  \begin{tabular}{llrrrll}
    \toprule
    Model & Set & $\Ret{none}$ & $\Ret{rand}$ & $\Ret{pred}$ & SG [95\% CI] & $\SGgt$ [95\% CI] \\
    \midrule
    \textit{NExT-GQA} \\
    Qwen2.5-VL             & C2 & .375 & .759 & .845 & +.086 [+.061,+.109] & +.118 [+.096,+.141] \\
                           & C3 & .367 & .427 & .722 & +.294 [+.227,+.361] & +.455 [+.393,+.516] \\
    VideoMind$^{\ddagger}$ & C2 & .698 & .775 & .804 & +.029 [+.006,+.052] & +.064 [+.039,+.089] \\
                           & C3 & .536 & .596 & .726 & +.130 [+.075,+.187] & +.182 [+.113,+.250] \\
    Grounded-VideoLLM      & C2 & .407 & .796 & .820 & +.024 [+.002,+.046] & +.089 [+.064,+.112] \\
                           & C3 & .456 & .644 & .770 & +.127 [+.073,+.178] & +.231 [+.165,+.295] \\
    GroundVTS              & C2 & .488 & .739 & .762 & +.023 [+.000,+.045] & +.059 [+.035,+.082] \\
                           & C3 & .492 & .552 & .613 & +.061 [+.005,+.117] & +.172 [+.110,+.233] \\
    VTimeLLM$^{\dagger}$   & C2 & .656 & .899 & .898 & -.001 [-.019,+.017] & +.002 [-.015,+.019] \\
                           & C3 & .698 & .877 & .883 & +.006 [-.031,+.044] & +.009 [-.033,+.050] \\
    \addlinespace
    InternVL2.5-8B$^{\S}$  & C2 & .427 & .787 & .835 & --- & +.099 \\
                           & C3 & .419 & .518 & .641 & --- & +.328 \\
    VideoLLaMA2-7B$^{\S}$  & C2 & .401 & .685 & .784 & --- & +.034 \\
                           & C3 & .476 & .540 & .661 & --- & +.157 \\
    \midrule
    \textit{QVH-ME} \\
    VideoChat-R1           & C2 & .337 & .445 & .803 & +.358 [+.310,+.406] & +.439 [+.393,+.485] \\
                           & C3 & .303 & .279 & .784 & +.505 [+.443,+.563] & +.642 [+.586,+.695] \\
    Qwen2.5-VL             & C2 & .344 & .452 & .780 & +.328 [+.281,+.375] & +.445 [+.399,+.491] \\
                           & C3 & .303 & .293 & .747 & +.454 [+.389,+.515] & +.647 [+.589,+.702] \\
    Grounded-VideoLLM      & C2 & .335 & .466 & .646 & +.180 [+.128,+.233] & +.290 [+.238,+.341] \\
                           & C3 & .290 & .363 & .593 & +.230 [+.154,+.302] & +.381 [+.302,+.456] \\
    VideoMind$^{\ddagger}$ & C2 & .452 & .520 & .689 & +.169 [+.116,+.220] & +.244 [+.190,+.297] \\
                           & C3 & .427 & .428 & .614 & +.186 [+.110,+.261] & +.291 [+.211,+.371] \\
    GroundVTS              & C2 & .468 & .434 & .525 & +.090 [+.048,+.133] & +.301 [+.249,+.352] \\
                           & C3 & .452 & .346 & .469 & +.123 [+.064,+.182] & +.400 [+.324,+.473] \\
    TimeChat$^{\dagger}$   & C2 & .508 & .593 & .600 & +.006 [-.039,+.050] & +.017 [-.034,+.070] \\
                           & C3 & .535 & .568 & .581 & +.013 [-.046,+.074] & +.008 [-.069,+.086] \\
    VTimeLLM$^{\dagger}$   & C2 & .852 & .905 & .899 & -.006 [-.035,+.021] & -.045 [-.077,-.012] \\
                           & C3 & .876 & .909 & .884 & -.025 [-.062,+.012] & -.045 [-.092,+.002] \\
    \addlinespace
    InternVL2.5-8B$^{\S}$  & C2 & .382 & .428 & .471 & --- & +.300 \\
    VideoLLaMA2-7B$^{\S}$  & C2 & .396 & .758 & .789 & --- & +.086 \\
    \bottomrule
  \end{tabular}
  \caption{Full per-model diagnostics. $^{\dagger}$The positive-control
  interval does not lie above zero. $^{\ddagger}$VideoMind's released answerer uses
  the base model weights; its $\Ret{none}$ diagnostic uses a 0.2\,s video
  sliver rather than a text-only input. $^{\S}$Reference models not
  evaluated as grounding models; Support Gain is omitted. Qwen2.5-VL also
  participates in the reference ensemble; see the sensitivity analysis
  below.}
  \label{tab:full}
\end{table*}

\begin{table}[!t]
  \centering
  \scriptsize
  \setlength{\tabcolsep}{4pt}
  \begin{tabular}{lrrrr}
    \toprule
    & \multicolumn{2}{c}{NExT-GQA} & \multicolumn{2}{c}{QVH-ME} \\
    \cmidrule(lr){2-3} \cmidrule(lr){4-5}
    & C2 & C3 & C2 & C3 \\
    \midrule
    \textit{Pairs of models with similar overlap} \\
    \quad pairs, $|\Delta\IoP| \leq 0.1$ & 1,040 & 218 & 1,805 & 1,003 \\
    \quad disagree on retention          & .237 & .372 & .294 & .320 \\
    \quad under random pairing           & .279 & .382 & .335 & .357 \\
    \quad gap (pp)                       & 4.2 & 1.1 & 4.1 & 3.7 \\
    \midrule
    \textit{Retention by IoP bin} \\
    \quad $[0.5, 0.7)$ & .836 & .761 & .805 & .783 \\
    \quad $[0.7, 0.9)$ & .861 & .809 & .803 & .764 \\
    \quad $[0.9, 1.0]$ & .813 & .683 & .779 & .765 \\
    \bottomrule
  \end{tabular}
  \caption{Additional overlap diagnostics. Similar IoP provides little
  advantage over random pairing, and retention does not increase across IoP
  bins. Perfect-IoP results are reported in the main paper.}
  \label{tab:overlap}
\end{table}

\begin{table}[!t]
  \centering
  \footnotesize
  \begin{tabular}{lrrrr}
    \toprule
    Model & $\Ngc$ & $\SG > 0$ & $\SG = 0$ & $\SG < 0$ \\
    \midrule
    \textit{NExT-GQA, C2} \\
    Qwen2.5-VL             & 397 & .305 & .622 & .073 \\
    VideoMind$^{\ddagger}$ & 307 & .290 & .612 & .098 \\
    Grounded-VideoLLM      & 197 & .284 & .604 & .112 \\
    GroundVTS              & 281 & .274 & .580 & .146 \\
    VTimeLLM$^{\dagger}$   & 114 & .158 & .772 & .070 \\
    \midrule
    \textit{QVH-ME, C2} \\
    VideoChat-R1           & 283 & .714 & .223 & .064 \\
    Grounded-VideoLLM      & 185 & .703 & .216 & .081 \\
    Qwen2.5-VL             & 283 & .682 & .233 & .085 \\
    VideoMind$^{\ddagger}$ & 215 & .674 & .260 & .065 \\
    TimeChat$^{\dagger}$   & 47  & .617 & .298 & .085 \\
    GroundVTS              & 103 & .583 & .301 & .117 \\
    VTimeLLM$^{\dagger}$   & 35  & .143 & .829 & .029 \\
    \bottomrule
  \end{tabular}
  \caption{Support-Gain sign among conventionally grounded-correct answers
  on C2. The C3 breakdown is reported in the main paper.}
  \label{tab:gc_c2}
\end{table}

\begin{table*}[t]
  \centering
  \small
  \begin{tabular}{llrrrr}
    \toprule
    & & Base & w/o Qwen & w/o InternVL & w/o VideoLLaMA2 \\
    \midrule
    \multirow{4}{*}{NExT-GQA}
      & C2 $N$        & 1116 & 962  & 982  & 965 \\
      & C3 $N$        & 248  & 197  & 217  & 233 \\
      & median $\rho$ & .93  & 1.00 & 1.00 & .90 \\
      & C3 mean SG    & .124 & .088 & .124 & .135 \\
    \midrule
    \multirow{4}{*}{QVH-ME}
      & C2 $N$        & 427  & 338  & 366  & 403 \\
      & C3 $N$        & 241  & 179  & 218  & 240 \\
      & median $\rho$ & .40  & .40  & .30  & .40 \\
      & C3 mean SG    & .212 & .207 & .225 & .218 \\
    \bottomrule
  \end{tabular}
  \caption{Leave-one-reference-model-out sensitivity. Each variant removes
  one model from the reference ensemble. The exact question sets vary,
  particularly when Qwen2.5-VL is removed on NExT-GQA, while the
  benchmark-level redundancy and Support-Gain trends remain qualitatively
  stable.}
  \label{tab:loo}
\end{table*}

\section{Reproducibility}
\label{app:repro}

\begin{itemize}
  \item A small number of questions are dropped for a model when a re-query
  does not yield a parseable option. Support Gain is computed over the
  questions completed by that model; the corresponding per-model sample
  counts are released with the outputs.
  \item Prediction-matched and annotation-matched controls are distinct and
  are matched to $|\Ehat|$ and $|\Egt|$, respectively. Each uses five
  deterministic draws.
  \item Random-control construction and sampling details are provided in
  App.~\ref{app:sampling}.
  \item C1--C3 membership flags are released directly rather than recomputed
  from the thresholds at evaluation time.
\end{itemize}

\section{QVH-ME Generation Prompts}
\label{app:prompts}

QVH-ME was generated with a two-stage \texttt{gemini-3.1-pro-preview}
pipeline using temperature 0.3 and JSON output. No system prompt was used
in either stage. Stage 1 receives only text---the human caption, clip
duration, and annotated interval---and generates a question, its labeled
answer, and a causal/temporal type. Stage 2 receives the Stage 1 output,
the same human caption, and the annotated video segment at 2\,fps, and
generates four distractors. The annotated timestamps are supplied as video
offsets in Stage 2, not as text.

\paragraph{Stage 1: question and answer.}
The exact user prompt is:
\begin{Verbatim}[fontsize=\footnotesize]
   Video duration:  {dur}s
   Target segment:  [{s}, {e}] ({L}s)
   Target caption:  "{caption}"

   For this target segment:
   1.  Generate ONE question that can ONLY
   be answered by watching this scene.  The
   question must be written in English.
   2.  Question type:  choose exactly one of
   causal (why/how) or temporal (when / what
   happens first).
   3.  Provide the single correct answer to
   the question.  Derive it from the
   caption.  Written in English, matching
   the style of a multiple-choice option.
   Response format (JSON only, no other
   text):
   {"question": "...", "answer_text":
   "...", "question_type": "causal" or
   "temporal"}
\end{Verbatim}

Stage 1 does not construct the five-way multiple-choice item: it outputs
only one question and one labeled answer. The four distractors are
generated in Stage 2.

\paragraph{Stage 2: distractors.}
The exact user prompt is:
\begin{Verbatim}[fontsize=\footnotesize]
   Target caption: "{caption}"
   Question: {question}
   Correct answer: {answer}

   The video segment provided is the target
   segment.

   Generate four distractor options for this
   question.

   Requirements:
   - Each distractor must be something that
   could plausibly happen in THIS setting,
   with the same people and objects.
   - Each distractor must NOT actually occur
   anywhere in this video segment.  You can
   see the segment; verify this.
   - Do not use actions or objects from a
   different scene or setting.  A viewer who
   sees a random other part of this video,
   but not this segment, must NOT be able to
   eliminate any distractor.
   - The distractors must not overlap with
   one another or with the correct answer.
   - Match the correct answer in length,
   specificity, and level of detail.  If the
   correct answer is short and general, the
   distractors must also be short and
   general.  Do not make distractors more
   specific than the correct answer.
   - If you cannot produce four distractors
   meeting these conditions, output {"skip":
   true, "reason": "..."}.

   Output (JSON only, no other text):
   {"distractors": ["...", "...", "...",
   "..."]}
\end{Verbatim}

The five answer choices are assembled as the labeled answer plus the four
distractors. Their positions are then shuffled deterministically with a
per-question seed derived from the query identifier. Empty or unparseable
generation responses are marked as failures, and Stage 2 outputs are
accepted only when exactly four distractors are returned.

\section{Evaluation Query Templates}
\label{app:templates}

\paragraph{Answer queries and re-queries.}
The same multiple-choice task is used to obtain the full-video response and
to re-query the model on the predicted, random, annotated, and
annotation-matched random windows. Thus the behavioral comparison changes
the video input rather than the question or answer choices. The default
prompt is:
\begin{Verbatim}[fontsize=\footnotesize]
   Question: {question}
   Options:
   (A) {a0}
   (B) {a1}
   (C) {a2}
   (D) {a3}
   (E) {a4}
   Answer with the letter only.
\end{Verbatim}

The full-video response $\afull$ is the evaluated model's own prediction,
not the ground-truth answer. Outputs are parsed first from A--E labels and,
if necessary, from an explicit answer/option expression or a matching
choice string. A parse failure is recorded as invalid and is not retried.
Decoding is greedy for all evaluated models.

Some model-native wrappers introduce small formatting differences while
preserving the same five-choice task. VideoMind uses the instruction
``Please only give the best option.''; VTimeLLM prepends a
\texttt{<video>} sentinel; InternVL prepends frame-image markers;
Grounded-VideoLLM prepends its image token; and TimeChat uses the common
prompt while priming the decoder with ``The answer is (''. The canonical
GroundVTS path uses the common prompt. VideoMind's blind diagnostic uses a
0.2\,s video sliver because its native interface does not support a clean
text-only video query.

\paragraph{Independent grounding query.}
The answer and grounding queries are separate. Although the adapter API
passes the predicted answer for interface compatibility, every canonical
grounding adapter ignores it: no grounding prompt contains $\afull$, the
predicted answer text, or the multiple-choice options. The common
question-conditioned task core is:
\begin{Verbatim}[fontsize=\footnotesize]
   Identify the single continuous time
   segment in the video that contains the
   visual evidence needed to answer the
   question.
   Question: {question}
\end{Verbatim}

Grounding output is model-specific; the native output form and conversion
to seconds are summarized below.

\begin{center}
  \small
  \begin{tabular}{lp{0.37\linewidth}p{0.26\linewidth}}
    \toprule
    Model & Native output & Conversion \\
    \midrule
    Qwen2.5-VL        & \texttt{start=X.X, end=Y.Y}  & absolute seconds \\
    VideoMind         & regression span              & normalized span $\times T$ \\
    Grounded-VideoLLM & \texttt{<0>}--\texttt{<299>} & $Tt/300$ \\
    GroundVTS         & \texttt{X to Y seconds}      & absolute seconds \\
    VTimeLLM          & \texttt{from X to Y}, 0--99  & $Tt/100$ \\
    VideoChat-R1      & \texttt{<answer>X to Y</answer>} & absolute seconds \\
    TimeChat          & \texttt{X - Y seconds}       & absolute seconds \\
    \bottomrule
  \end{tabular}
\end{center}

\paragraph{Model-specific grounding templates.}
For Qwen2.5-VL, the shared question core is followed by ``The video is
\{duration\} seconds long. Return exactly one segment in absolute seconds.
Format only: \texttt{start=X.X, end=Y.Y}.'' GroundVTS uses the same core
and duration anchor but requests ``\texttt{X to Y seconds}.'' VideoChat-R1
uses the same core and duration anchor and requests the interval inside
\texttt{<answer></answer>} tags. TimeChat requests
``\texttt{start - end seconds}'' and additionally uses its native system
message instructing the model to understand the supplied visual content
and follow the user's instructions. Grounded-VideoLLM prepends its image
token and \texttt{<timestamp\_grounding>} token to the question core and
decodes 300 discrete temporal tokens. VTimeLLM prepends \texttt{<video>}
and asks ``During which frames does this evidence appear?'', interpreting
the returned 0--99 indices relative to the video duration. VideoMind uses
its native grounder-role instruction and reads the highest-confidence span
from the model's regression head rather than from generated timestamp
text.

For Qwen2.5-VL, GroundVTS, and VideoChat-R1, the processor receives the
effective sampling rate $\mathrm{fps}_{\mathrm{eff}} = N_{\mathrm{frames}}/T$
so that the temporal grid is aligned to the video's real duration.

\section{Random-Control Sampling}
\label{app:sampling}

Both controls use five deterministic draws. For window length $\ell$, the
start is uniform on $[0, T - \ell]$. Candidates are accepted when their IoP
overlap with every forbidden region is below .2, with at most 100 attempts;
otherwise the lowest-overlap candidate is retained. A whole-video window is
used when $\ell \geq T$.

\begin{center}
  \small
  \begin{tabular}{lll}
    \toprule
    Control & Length & Forbidden region(s) \\
    \midrule
    Prediction-matched & $|\Ehat|$ & $\Ehat$ and $\Egt$ \\
    Annotation-matched & $|\Egt|$  & $\Egt$ \\
    \bottomrule
  \end{tabular}
\end{center}

The prediction-matched control is model-specific because its duration and
rejection constraint depend on $\Ehat$, although its random-number stream
is model-independent. The annotation-matched control depends only on
$\Egt$ and is shared across models for the reported positive-control and
reference baseline results.

}{}

\end{document}


\maketitle
\thispagestyle{empty}
\appendix

\section{Additional Analyses}
\label{supp:analyses}

\begin{table}[t]
  \centering
  \scriptsize
  \setlength{\tabcolsep}{3pt}
  \begin{tabular}{lrrcr}
    \toprule
    & & & C2: $\SG/\SGgt/$ & \\
    Model & Acc. & mIoU/R@1 & ratio & SG (C3) \\
    \midrule
    \textit{NExT-GQA ($N = 2{,}268$)} \\
    Qwen2.5-VL            & .795 & .318/.277 & +.086/+.118/.73 & +.294 \\
    VideoMind             & .717 & .239/.227 & +.029/+.064/.45 & +.130 \\
    Grounded-VideoLLM     & .754 & .204/.139 & +.024/+.089/.27 & +.127 \\
    GroundVTS             & .724 & .223/.181 & +.023/+.059/.39 & +.061 \\
    VTimeLLM$^{\dagger}$  & .421 & .233/.196 & -.001/+.002/--  & +.006 \\
    \addlinespace
    \textit{Reference models} \\
    InternVL2.5-8B        & .806 & .220/.170 & --/+.099/-- & -- \\
    VideoLLaMA2-7B        & .692 & .112/.087 & --/+.034/-- & -- \\
    \midrule
    \textit{QVH-ME ($N = 763$)} \\
    VideoChat-R1          & .831 & .552/.609 & +.358/+.439/.82 & +.505 \\
    Qwen2.5-VL            & .837 & .489/.494 & +.328/+.445/.74 & +.454 \\
    Grounded-VideoLLM     & .688 & .439/.453 & +.180/+.290/.62 & +.230 \\
    VideoMind             & .713 & .492/.556 & +.169/+.244/.69 & +.186 \\
    GroundVTS             & .754 & .159/.163 & +.090/+.301/.30 & +.123 \\
    TimeChat$^{\dagger}$  & .452 & .063/.008 & +.006/+.017/--  & +.013 \\
    VTimeLLM$^{\dagger}$  & .292 & .252/.257 & -.006/-.045/--  & -.025 \\
    \addlinespace
    \textit{Reference models} \\
    InternVL2.5-8B        & .748 & .107/.073 & --/+.300/-- & -- \\
    VideoLLaMA2-7B        & .588 & .156/.065 & --/+.086/-- & -- \\
    \bottomrule
  \end{tabular}
  \caption{Per-model answer accuracy, localization, Support Gain, and
  annotated-window positive-control contrast. Localization is shown as
  mIoU/R@1 at $\IoU \geq 0.5$; the C2 support column shows
  $\SG/\SGgt/$SG-to-positive-control ratio. The ratio is reported only when
  the positive control is measurable. $^{\dagger}$The positive-control
  interval does not lie above zero, so the ratio is not interpreted. Support Gain for
  the reference models is omitted because they participate in defining the
  measurability sets rather than being evaluated as grounding systems.
  QVH-ME R@1 values for VideoChat-R1 and Qwen2.5-VL match those reported in
  the main paper.}
  \label{tab:s_axes}
\end{table}

\paragraph{Answering, localization, and support are complementary axes.}
Table~\ref{tab:s_axes} places full-video answer accuracy, temporal
localization, and Support Gain side by side. The comparison reinforces the
main-paper observation that improvements in one axis need not transfer
proportionally to another. On QVH-ME, for example, VideoChat-R1 improves
R@1 at $\IoU \geq 0.5$ over Qwen2.5-VL (.609 versus .494), while their C2
Support Gains are much closer (.358 versus .328). Across models more
broadly, answer accuracy and localization likewise do not determine the
amount of distinctive behavioral support supplied by the predicted interval.

For models whose annotated-window positive control is measurable, we also
report the descriptive ratio $\SG/\SGgt$ on C2. The ratio expresses the
contrast obtained from the model-predicted window relative to the
annotated-window contrast under the same intervention. It is useful for
distinguishing a small absolute Support Gain that accompanies a small
available positive-control contrast from one that represents only a small
fraction of that contrast. We use this quantity only as an auxiliary
diagnostic, do not assign it a separate metric name, and do not interpret
it when the positive control is not measurable. The ratio is not
constrained to $[0, 1]$.

\paragraph{Full retention decomposition.}
Table~\ref{tab:s_full} expands the primary model table with C2 retention
components and bootstrap intervals. The decomposition separates a small
Support Gain caused by high random-window retention from one caused by low
predicted-window retention. The annotated-window positive control is shown
in the final column so that Support Gain can be interpreted together with
the model's responsiveness to temporal intervention.

\begin{table*}[t]
  \centering
  \scriptsize
  \begin{tabular}{llrrrll}
    \toprule
    Model & Set & $\Ret{none}$ & $\Ret{rand}$ & $\Ret{pred}$ & SG [95\% CI] & $\SGgt$ [95\% CI] \\
    \midrule
    \textit{NExT-GQA} \\
    Qwen2.5-VL             & C2 & .375 & .759 & .845 & +.086 [+.061,+.109] & +.118 [+.096,+.141] \\
                           & C3 & .367 & .427 & .722 & +.294 [+.227,+.361] & +.455 [+.393,+.516] \\
    VideoMind$^{\ddagger}$ & C2 & .698 & .775 & .804 & +.029 [+.006,+.052] & +.064 [+.039,+.089] \\
                           & C3 & .536 & .596 & .726 & +.130 [+.075,+.187] & +.182 [+.113,+.250] \\
    Grounded-VideoLLM      & C2 & .407 & .796 & .820 & +.024 [+.002,+.046] & +.089 [+.064,+.112] \\
                           & C3 & .456 & .644 & .770 & +.127 [+.073,+.178] & +.231 [+.165,+.295] \\
    GroundVTS              & C2 & .488 & .739 & .762 & +.023 [+.000,+.045] & +.059 [+.035,+.082] \\
                           & C3 & .492 & .552 & .613 & +.061 [+.005,+.117] & +.172 [+.110,+.233] \\
    VTimeLLM$^{\dagger}$   & C2 & .656 & .899 & .898 & -.001 [-.019,+.017] & +.002 [-.015,+.019] \\
                           & C3 & .698 & .877 & .883 & +.006 [-.031,+.044] & +.009 [-.033,+.050] \\
    \midrule
    \textit{QVH-ME} \\
    VideoChat-R1           & C2 & .337 & .445 & .803 & +.358 [+.310,+.406] & +.439 [+.393,+.485] \\
                           & C3 & .303 & .279 & .784 & +.505 [+.443,+.563] & +.642 [+.586,+.695] \\
    Qwen2.5-VL             & C2 & .344 & .452 & .780 & +.328 [+.281,+.375] & +.445 [+.399,+.491] \\
                           & C3 & .303 & .293 & .747 & +.454 [+.389,+.515] & +.647 [+.589,+.702] \\
    Grounded-VideoLLM      & C2 & .335 & .466 & .646 & +.180 [+.128,+.233] & +.290 [+.238,+.341] \\
                           & C3 & .290 & .363 & .593 & +.230 [+.154,+.302] & +.381 [+.302,+.456] \\
    VideoMind$^{\ddagger}$ & C2 & .452 & .520 & .689 & +.169 [+.116,+.220] & +.244 [+.190,+.297] \\
                           & C3 & .427 & .428 & .614 & +.186 [+.110,+.261] & +.291 [+.211,+.371] \\
    GroundVTS              & C2 & .468 & .434 & .525 & +.090 [+.048,+.133] & +.301 [+.249,+.352] \\
                           & C3 & .452 & .346 & .469 & +.123 [+.064,+.182] & +.400 [+.324,+.473] \\
    TimeChat$^{\dagger}$   & C2 & .508 & .593 & .600 & +.006 [-.039,+.050] & +.017 [-.034,+.070] \\
                           & C3 & .535 & .568 & .581 & +.013 [-.046,+.074] & +.008 [-.069,+.086] \\
    VTimeLLM$^{\dagger}$   & C2 & .852 & .905 & .899 & -.006 [-.035,+.021] & -.045 [-.077,-.012] \\
                           & C3 & .876 & .909 & .884 & -.025 [-.062,+.012] & -.045 [-.092,+.002] \\
    \bottomrule
  \end{tabular}
  \caption{Full retention decomposition for evaluated grounding models.
  Both intervals are 95\% item-level bootstrap percentile intervals
  ($B{=}5000$, one shared resample).
  $^{\dagger}$The annotated-window positive-control interval does not lie
  above zero (it contains zero in every cell except VTimeLLM on QVH-ME C2,
  where it lies entirely below zero), so near-zero Support Gain is not
  interpreted as weak support for these models. $^{\ddagger}$VideoMind's released answerer uses the base model
  weights; its $\Ret{none}$ diagnostic uses a 0.2\,s video sliver rather
  than a text-only input.}
  \label{tab:s_full}
\end{table*}

\paragraph{Overlap remains an incomplete proxy.}
Table~\ref{tab:s_overlap} complements the perfect-IoP analysis in the main
paper. Predictions from different models with similar IoP still disagree on
whether the full-video response is retained, and retention does not
increase monotonically across the high-IoP bins. Binned by IoU, retention
increases with overlap, yet 11.6\% (NExT-GQA) and 14.3\% (QVH-ME) of C2
predictions with $\IoU \geq .9$ still fail to reproduce the full-video
response. At the question level,
replacing IoP with IoU yields the same qualitative conclusion: pooled
Spearman(IoU, SG) is .091/.166 on NExT-GQA C2/C3 and .283/.344 on QVH-ME
C2/C3. Restricting to model--dataset pairs with a measurable positive
control changes these values to .099/.193 and .279/.339, respectively, and
leave-one-model-out estimates vary only modestly. Aggregation level does
not change this interpretation: on C2, the per-model Spearman correlation
between mean IoU and mean Support Gain is .600 on NExT-GQA ($n = 5$) and
.857 on QVH-ME ($n = 7$); these values capture between-model variation and
should not be read as evidence that a higher-overlap prediction is more
supportive for a given model and question.

\begin{table}[t]
  \centering
  \scriptsize
  \setlength{\tabcolsep}{4pt}
  \begin{tabular}{lrrrr}
    \toprule
    & \multicolumn{2}{c}{NExT-GQA} & \multicolumn{2}{c}{QVH-ME} \\
    \cmidrule(lr){2-3} \cmidrule(lr){4-5}
    & C2 & C3 & C2 & C3 \\
    \midrule
    \textit{Pairs of models with similar overlap} \\
    Pairs, $|\Delta\IoP| \leq 0.1$ & 1,040 & 218 & 1,805 & 1,003 \\
    Disagree on retention          & .237 & .372 & .294 & .320 \\
    Under random pairing           & .279 & .382 & .335 & .357 \\
    Gap (pp)                       & 4.2 & 1.1 & 4.1 & 3.7 \\
    \midrule
    \textit{Retention by IoP bin} \\
    $[0.5, 0.7)$ & .836 & .761 & .805 & .783 \\
    $[0.7, 0.9)$ & .861 & .809 & .803 & .764 \\
    $[0.9, 1.0]$ & .813 & .683 & .779 & .765 \\
    \midrule
    \textit{Retention by IoU bin} \\
    $[0.5, 0.7)$ & .834 & .757 & .814 & .785 \\
    $[0.7, 0.9)$ & .874 & .788 & .846 & .820 \\
    $[0.9, 1.0]$ & .884 & .826 & .857 & .853 \\
    \bottomrule
  \end{tabular}
  \caption{Additional overlap diagnostics. Similar overlap provides only a
  small advantage over random model pairing, and higher IoP does not imply
  higher retention within the reported high-overlap regime. Binning by IoU
  instead of IoP, retention rises with overlap, but even in the top bin
  11.6\% (NExT-GQA C2) to 17.4\% (NExT-GQA C3, $N = 23$) of predictions do
  not reproduce the full-video response. All evaluated models are pooled;
  bin sizes range from 23 to 1,004 (question, model) pairs.}
  \label{tab:s_overlap}
\end{table}

\paragraph{Grounded-correct answers on the broader C2 set.}
The main paper reports the evidence-specific C3 breakdown.
Table~\ref{tab:s_gc} shows the broader C2 regime. A large $\SG = 0$ share
on NExT-GQA indicates that many conventionally grounded-correct predictions
retain the response no more often than their matched random controls even
before the evidence-specific C3 restriction.

\begin{table}[t]
  \centering
  \footnotesize
  \begin{tabular}{lrrrr}
    \toprule
    Model & $\Ngc$ & $\SG > 0$ & $\SG = 0$ & $\SG < 0$ \\
    \midrule
    \textit{NExT-GQA, C2} \\
    Qwen2.5-VL             & 397 & .305 & .622 & .073 \\
    VideoMind$^{\ddagger}$ & 307 & .290 & .612 & .098 \\
    Grounded-VideoLLM      & 197 & .284 & .604 & .112 \\
    GroundVTS              & 281 & .274 & .580 & .146 \\
    VTimeLLM$^{\dagger}$   & 114 & .158 & .772 & .070 \\
    \midrule
    \textit{QVH-ME, C2} \\
    VideoChat-R1           & 283 & .714 & .223 & .064 \\
    Grounded-VideoLLM      & 185 & .703 & .216 & .081 \\
    Qwen2.5-VL             & 283 & .682 & .233 & .085 \\
    VideoMind$^{\ddagger}$ & 215 & .674 & .260 & .065 \\
    TimeChat$^{\dagger}$   & 47  & .617 & .298 & .085 \\
    GroundVTS              & 103 & .583 & .301 & .117 \\
    VTimeLLM$^{\dagger}$   & 35  & .143 & .829 & .029 \\
    \bottomrule
  \end{tabular}
  \caption{Support-Gain sign among conventionally grounded-correct answers
  on C2. $\Ngc$ is the number of conventionally grounded-correct answers.
  The C3 breakdown is reported in the main paper.}
  \label{tab:s_gc}
\end{table}

\paragraph{Correctness-conditioned Support Gain.}
Support Gain scores retention of the model's own full-video response
$\afull$, so a confidently retained incorrect response could in principle
register as supported. Table~\ref{tab:a1_correctness_conditioned} splits
every (model, set) cell by whether $\afull$ matches the ground truth. The
split does not change the direction of the effect but concentrates it.
Support Gain is carried by the questions whose full-video response is
correct: $\SG_{\mathrm{correct}} - \SG_{\mathrm{incorrect}}$ is positive in
all 24 (model, set) cells (median $+.196$) with a 95\% CI excluding zero
in 19 of 24, and in 11 of the 12 C3 cells (median $+.23$ on C3).
On the incorrect subset the point estimates sit near zero (median
$-.017$); no cell has an interval above zero, three lie entirely below it,
and on NExT-GQA C3 all five models are negative. The positive control
splits the same way ($\SGgt$ positive in 24 of 24 correct cells versus 2
of 24 incorrect cells). Confidently retained incorrect responses therefore
contribute little to the reported Support Gain. The incorrect subset is
small for the stronger models (7--13\% of C3 for Qwen2.5-VL and
VideoChat-R1), so their incorrect-cell intervals are wide.

\begin{table*}[t]
\centering
\scriptsize
\setlength{\tabcolsep}{3pt}
\resizebox{\textwidth}{!}{%
\begin{tabular}{lllrrrrlrl}
\toprule
Model & Set & $a_{\text{full}}$ & $N$ & Ret(none) & Ret(rand) & Ret(pred) & SG [95\% CI] & SG$_{\text{gt}}$ & $\Delta$SG [95\% CI] \\
\midrule
\multicolumn{10}{l}{\textit{NExT-GQA}} \\
Qwen2.5-VL & C2 & correct & 990 & .344 & .768 & .858 & $+0.090$ [$+.065,+.116$] & $+0.143$ & $+0.036$ [$-.050,+.123$] \\
 &  & incorrect & 126 & .611 & .692 & .746 & $+0.054$ [$-.032,+.137$] & $-0.076$ &  \\
 & C3 & correct & 215 & .326 & .366 & .721 & $+0.355$ [$+.283,+.427$] & $+0.546$ & $+0.458$ [$+.293,+.630$] \\
 &  & incorrect & 33 & .636 & .830 & .727 & $-0.103$ [$-.267,+.042$] & $-0.127$ &  \\
\addlinespace
VideoMind$^{\ddagger}$ & C2 & correct & 857 & .697 & .790 & .837 & $+0.046$ [$+.021,+.072$] & $+0.112$ & $+0.074$ [$+.015,+.135$] \\
 &  & incorrect & 259 & .703 & .723 & .695 & $-0.028$ [$-.083,+.027$] & $-0.098$ &  \\
 & C3 & correct & 155 & .426 & .498 & .710 & $+0.212$ [$+.142,+.280$] & $+0.374$ & $+0.218$ [$+.109,+.333$] \\
 &  & incorrect & 93 & .720 & .759 & .753 & $-0.006$ [$-.092,+.077$] & $-0.139$ &  \\
\addlinespace
Grounded-VideoLLM & C2 & correct & 882 & .362 & .810 & .845 & $+0.035$ [$+.010,+.060$] & $+0.136$ & $+0.051$ [$-.007,+.108$] \\
 &  & incorrect & 234 & .577 & .743 & .726 & $-0.016$ [$-.068,+.033$] & $-0.088$ &  \\
 & C3 & correct & 171 & .374 & .586 & .772 & $+0.186$ [$+.120,+.253$] & $+0.386$ & $+0.191$ [$+.086,+.296$] \\
 &  & incorrect & 77 & .636 & .771 & .766 & $-0.005$ [$-.086,+.075$] & $-0.116$ &  \\
\addlinespace
GroundVTS & C2 & correct & 824 & .454 & .762 & .803 & $+0.041$ [$+.017,+.066$] & $+0.079$ & $+0.071$ [$+.016,+.127$] \\
 &  & incorrect & 292 & .586 & .673 & .644 & $-0.029$ [$-.080,+.021$] & $0.000$ &  \\
 & C3 & correct & 139 & .446 & .465 & .583 & $+0.118$ [$+.040,+.197$] & $+0.341$ & $+0.129$ [$+.018,+.242$] \\
 &  & incorrect & 109 & .550 & .662 & .651 & $-0.011$ [$-.088,+.066$] & $-0.049$ &  \\
\addlinespace
VTimeLLM$^{\dagger}$ & C2 & correct & 417 & .576 & .905 & .921 & $+0.016$ [$-.011,+.043$] & $+0.021$ & $+0.028$ [$-.008,+.064$] \\
 &  & incorrect & 696 & .704 & .896 & .884 & $-0.012$ [$-.035,+.011$] & $-0.010$ &  \\
 & C3 & correct & 69 & .710 & .843 & .899 & $+0.055$ [$+.000,+.113$] & $+0.147$ & $+0.068$ [$-.003,+.143$] \\
 &  & incorrect & 179 & .693 & .891 & .877 & $-0.013$ [$-.063,+.032$] & $-0.044$ &  \\
\midrule
\multicolumn{10}{l}{\textit{QVH-ME}} \\
VideoChat-R1 & C2 & correct & 385 & .332 & .450 & .842 & $+0.392$ [$+.343,+.438$] & $+0.483$ & $+0.339$ [$+.155,+.525$] \\
 &  & incorrect & 42 & .381 & .400 & .452 & $+0.052$ [$-.124,+.233$] & $+0.010$ &  \\
 & C3 & correct & 216 & .296 & .274 & .819 & $+0.545$ [$+.485,+.606$] & $+0.713$ & $+0.385$ [$+.160,+.615$] \\
 &  & incorrect & 25 & .360 & .320 & .480 & $+0.160$ [$-.064,+.384$] & $-0.017$ &  \\
\addlinespace
Qwen2.5-VL & C2 & correct & 396 & .333 & .455 & .808 & $+0.354$ [$+.306,+.403$] & $+0.478$ & $+0.354$ [$+.152,+.559$] \\
 &  & incorrect & 31 & .484 & .419 & .419 & $+0.000$ [$-.206,+.200$] & $0.000$ &  \\
 & C3 & correct & 222 & .297 & .291 & .779 & $+0.488$ [$+.425,+.552$] & $+0.705$ & $+0.436$ [$+.166,+.709$] \\
 &  & incorrect & 19$^{\ast}$ & .368 & .316 & .368 & $+0.053$ [$-.211,+.316$] & $-0.106$ &  \\
\addlinespace
Grounded-VideoLLM & C2 & correct & 305 & .272 & .470 & .757 & $+0.288$ [$+.228,+.345$] & $+0.465$ & $+0.376$ [$+.261,+.490$] \\
 &  & incorrect & 122 & .492 & .457 & .369 & $-0.089$ [$-.187,+.011$] & $-0.147$ &  \\
 & C3 & correct & 163 & .196 & .312 & .706 & $+0.394$ [$+.315,+.471$] & $+0.664$ & $+0.507$ [$+.362,+.652$] \\
 &  & incorrect & 78 & .487 & .472 & .359 & $-0.113$ [$-.241,+.010$] & $-0.205$ &  \\
\addlinespace
VideoMind$^{\ddagger}$ & C2 & correct & 320 & .456 & .533 & .812 & $+0.279$ [$+.224,+.333$] & $+0.413$ & $+0.442$ [$+.318,+.563$] \\
 &  & incorrect & 107 & .439 & .480 & .318 & $-0.163$ [$-.269,-.056$] & $-0.263$ &  \\
 & C3 & correct & 168 & .399 & .389 & .750 & $+0.361$ [$+.286,+.436$] & $+0.589$ & $+0.577$ [$+.417,+.732$] \\
 &  & incorrect & 73 & .493 & .518 & .301 & $-0.216$ [$-.356,-.079$] & $-0.403$ &  \\
\addlinespace
GroundVTS & C2 & correct & 330 & .485 & .444 & .567 & $+0.122$ [$+.072,+.172$] & $+0.369$ & $+0.141$ [$+.046,+.235$] \\
 &  & incorrect & 97 & .412 & .400 & .381 & $-0.019$ [$-.103,+.066$] & $+0.053$ &  \\
 & C3 & correct & 177 & .435 & .321 & .497 & $+0.176$ [$+.107,+.245$] & $+0.537$ & $+0.201$ [$+.081,+.316$] \\
 &  & incorrect & 64 & .500 & .416 & .391 & $-0.025$ [$-.119,+.072$] & $-0.010$ &  \\
\addlinespace
TimeChat$^{\dagger}$ & C2 & correct & 183 & .437 & .564 & .628 & $+0.064$ [$-.002,+.136$] & $+0.290$ & $+0.102$ [$+.012,+.196$] \\
 &  & incorrect & 244 & .561 & .616 & .578 & $-0.038$ [$-.096,+.020$] & $-0.189$ &  \\
 & C3 & correct & 84 & .417 & .414 & .583 & $+0.169$ [$+.067,+.271$] & $+0.446$ & $+0.239$ [$+.115,+.361$] \\
 &  & incorrect & 157 & .599 & .650 & .580 & $-0.070$ [$-.143,+.001$] & $-0.225$ &  \\
\addlinespace
VTimeLLM$^{\dagger}$ & C2 & correct & 125 & .784 & .886 & .904 & $+0.018$ [$-.026,+.058$] & $+0.026$ & $+0.034$ [$-.022,+.088$] \\
 &  & incorrect & 301 & .880 & .913 & .897 & $-0.016$ [$-.051,+.018$] & $-0.074$ &  \\
 & C3 & correct & 62 & .871 & .874 & .919 & $+0.045$ [$+.003,+.090$] & $+0.058$ & $+0.094$ [$+.032,+.158$] \\
 &  & incorrect & 179 & .877 & .921 & .872 & $-0.049$ [$-.095,-.004$] & $-0.079$ &  \\
\bottomrule
\end{tabular}}
\caption{Correctness-conditioned Support Gain. Each (model, set) cell is split by whether the full-video response $a_{\text{full}}$ matches the ground truth. $\Delta$SG $=$ SG$_{\text{correct}}-$SG$_{\text{incorrect}}$. Intervals are independent per-cell item-level bootstraps ($B{=}5000$), so the unconditioned intervals in Table~\ref{tab:s_full}, which share one resample across models, may differ in the third decimal. $^{\dagger}$The positive-control interval does not lie above zero (reported, not interpreted). $^{\ddagger}$VideoMind's released answerer uses the base model weights. $^{\ast}$Cell with $N<20$.}
\label{tab:a1_correctness_conditioned}
\end{table*}

\paragraph{Window presentation.}
Showing a model only a window changes the input in more ways than the
evidence it contains: the number of frames, their sampling rate, and their
positions all change. To separate this from the behavioral effect of the
window itself, we re-query Qwen2.5-VL on QVH-ME C3 with the same predicted
and random windows under two alternative presentations
(Table~\ref{tab:b1_presentation}). \emph{Mask} keeps the full-length
frame grid and blacks out frames outside the window, so frame count,
sampling rate, and positions are identical to the full-video query;
\emph{margin} crops but adds 5\,s of context on each side. Support Gain is
$+.454$ under the reported crop, $+.407$ under mask, and $+.486$ under
margin, with every interval well above zero. Relative to crop, mask lowers
Support Gain by $.046$ ($[-.091, -.003]$) and margin raises it by $.032$
($[-.009, +.077]$); both differences are at most about a tenth of the
reported value. Under mask, $\Ret{pred}$ is identical to crop (.747) and the whole
difference comes from $\Ret{rand}$ (.293 $\rightarrow$ .339), i.e., random
windows are retained slightly more often when shown in the full-length
grid. At the question level, crop and mask agree on $\Ret{pred}$ for 219
of 241 questions and crop and margin for 220 of 241
(Table~\ref{tab:b1_disagree}); the disagreements fall on short predicted
windows (median 7.3\,s versus 16.4\,s overall, i.e., about six sampled
frames instead of fourteen), which is where the presentation of a window
differs most. Nine random windows across five questions are shorter than
the frame spacing and contain no sampled frame; excluding those questions
moves every value by at most .013. This check covers one model and one
benchmark; the presentation effect is small here but need not be small
for every model.

\begin{table*}[t]
  \centering
  \scriptsize
    \begin{tabular}{lrrrll}
    \toprule
    Presentation & $\Ret{none}$ & $\Ret{rand}$ & $\Ret{pred}$ & SG [95\% CI] & $\Delta$SG vs.\ crop [CI] \\
    \midrule
    Crop (reported)      & .303 & .293 & .747 & +.454 [+.389,+.515] & --- \\
    Mask$^{a}$           & .303 & .339 & .747 & +.407 [+.340,+.474] & $-$.046 [$-$.091,$-$.003] \\
    Margin $\pm$5\,s     & .303 & .315 & .801 & +.486 [+.423,+.547] & +.032 [$-$.009,+.077] \\
    \midrule
    \multicolumn{6}{l}{\textit{Excluding the 5 questions with a zero-frame random window ($N = 236$)}} \\
    Crop                 & .309 & .297 & .758 & +.462 [+.398,+.524] & --- \\
    Mask                 & .309 & .345 & .754 & +.409 [+.343,+.476] & $-$.053 [$-$.096,$-$.008] \\
    Margin $\pm$5\,s     & .309 & .320 & .814 & +.493 [+.430,+.558] & +.031 [$-$.011,+.075] \\
    \bottomrule
  \end{tabular}
  \caption{Window presentation and Support Gain (Qwen2.5-VL, QVH-ME C3,
  $N = 241$). \emph{Crop}: only the frames inside the window, as in the
  main paper. \emph{Mask}: the full-length frame grid (128 frames) with
  frames outside the window replaced by black, so frame count, sampling
  rate, and positions are unchanged. \emph{Margin}: crop widened by 5\,s on
  each side (clipped at the clip boundary). The same predicted and random
  windows are used in all three conditions; $\Delta$SG intervals are paired
  item-level bootstraps ($B = 5000$). $^{a}$Nine random windows (five
  questions) shorter than the frame spacing contain no sampled frame; under
  crop they yield an empty input and are scored as not retained, and the
  same rule is applied under mask, where they become an all-black input.}
  \label{tab:b1_presentation}
\end{table*}

\begin{table}[t]
  \centering
  \scriptsize
  \begin{tabular}{lrrr}
    \toprule
    Questions & $N$ & median $|\Ehat|$ (s) & median frames in $\Ehat$ \\
    \midrule
    All C3                                 & 241 & 16.4 & 14 \\
    \addlinespace
    Crop = mask                            & 219 & 17.4 & 15 \\
    Crop retained, mask not                & 11  & 13.3 & 11 \\
    Mask retained, crop not                & 11  & 6.1  & 5 \\
    \addlinespace
    Crop = margin                          & 220 & 17.5 & 15 \\
    Crop retained, margin not              & 4   & 13.3 & 12 \\
    Margin retained, crop not              & 17  & 7.4  & 6 \\
    \bottomrule
  \end{tabular}
  \caption{Question-level agreement of $\Ret{pred}$ between crop and the
  two alternative presentations (Qwen2.5-VL, QVH-ME C3). Disagreements
  concentrate on short predicted windows.}
  \label{tab:b1_disagree}
\end{table}

\paragraph{Residual random-window support.}
C3 is defined at the question level using the reference models and does not
force every evaluated model to distinguish its prediction from arbitrary
windows. Requiring both $\Ret{none} = 0$ and $\Ret{rand} \geq 0.6$
identifies residual random-window support in 19.0\% of NExT-GQA and 11.6\%
of QVH-ME model--question cases. The effect is repeated across questions
and models rather than being confined to isolated examples
(Table~\ref{tab:s_residual}).

\begin{table}[t]
  \centering
  \small
  \begin{tabular}{lrr}
    \toprule
    & NExT-GQA & QVH-ME \\
    \midrule
    Model--question cases      & 19.0\% & 11.6\% \\
    Questions, $\geq 1$ model  & 60.5\% & 49.4\% \\
    Questions, $\geq 2$ models & 24.2\% & 19.5\% \\
    Questions, $\geq 3$ models & 8.1\%  & 10.0\% \\
    \bottomrule
  \end{tabular}
  \caption{Residual random-window support on C3 after requiring
  $\Ret{none} = 0$ and $\Ret{rand} \geq 0.6$.}
  \label{tab:s_residual}
\end{table}

Restricting to model--dataset pairs with measurable positive controls
changes the model--question rates only to 18.0\% and 11.0\%. Varying the
random-retention threshold from .4 to .8 changes the magnitude
monotonically without changing the qualitative pattern. Negative-SG cases
also persist after controlling for redundancy, localization quality, and
window length. Because the grounding query never receives $\afull$, a
negative Support Gain should not be read as a claim about the model's
internal computation. Within-model correlations between predicted length
and Support Gain range from $-.07$ to $+.20$; predictions shorter than one
second are rare (0--3\%), and predictions spanning more than 90\% of the
video are rare except for Grounded-VideoLLM on NExT-GQA (22.7\%).

\subsection{Reference-Model Sensitivity}
\label{supp:sensitivity}

Qwen2.5-VL contributes to the reference baselines that define C1--C3 and
is also evaluated as a grounding model. We therefore recompute the
conditions after removing each reference model in turn. With two
references, C2 keeps the same semantic requirement---at least one
additional reference model becomes correct---and therefore uses
$u - b \geq 1/2$.

Table~\ref{tab:s_loo} shows that QVH-ME retains lower median redundancy and
a larger C3 share than NExT-GQA under every leave-one-out ensemble. The
largest movement occurs when Qwen2.5-VL is removed on NExT-GQA: C3
decreases from 248 to 197 questions and mean C3 SG from .124 to .088. The
characteristic increase from C1/C2 to C3 nevertheless remains, as does the
broad model-level pattern. Qwen2.5-VL itself remains positive when
evaluated on sets defined without its reference outputs (C3 $\SG = .187$,
95\% CI $[.108, .264]$ on NExT-GQA; $= .412$, $[.337, .489]$ on QVH-ME).

\begin{table}[t]
  \centering
  \scriptsize
  \setlength{\tabcolsep}{2pt}
  \begin{tabular}{llrrrr}
    \toprule
    & & Base & w/o Qwen & w/o InternVL & w/o VideoLLaMA2 \\
    \midrule
    \multirow{4}{*}{NExT-GQA}
      & C2 $N$        & 1116 & 962  & 982  & 965 \\
      & C3 $N$        & 248  & 197  & 217  & 233 \\
      & median $\rho$ & .93  & 1.00 & 1.00 & .90 \\
      & C3 mean SG    & .124 & .088 & .124 & .135 \\
    \midrule
    \multirow{4}{*}{QVH-ME}
      & C2 $N$        & 427  & 338  & 366  & 403 \\
      & C3 $N$        & 241  & 179  & 218  & 240 \\
      & median $\rho$ & .40  & .40  & .30  & .40 \\
      & C3 mean SG    & .212 & .207 & .225 & .218 \\
    \bottomrule
  \end{tabular}
  \caption{Leave-one-reference-model-out sensitivity. The exact selected
  questions vary, while the benchmark-level redundancy and Support-Gain
  trends remain qualitatively stable.}
  \label{tab:s_loo}
\end{table}

\begin{figure}[t]
  \centering
  \includegraphics[width=0.9\linewidth]{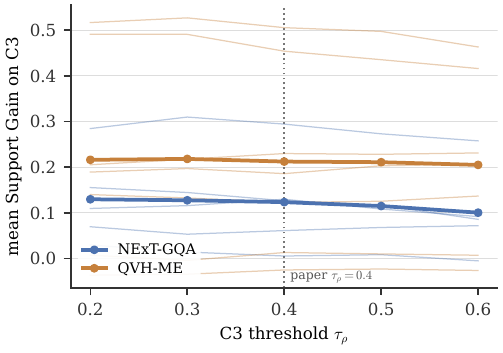}
  \caption{Mean C3 Support Gain as a function of the C3 threshold
  $\tau_\rho$ ($\tau_u = 1/3$). Thick lines are the model mean; thin lines
  are individual models. The dotted line marks the reported setting.}
  \label{fig:a2_rho_sweep}
\end{figure}

\paragraph{Threshold sensitivity.}
C2 and C3 are defined by two constants, $\tau_u = 1/3$ and
$\tau_\rho = 0.4$. Because three reference models make $u - b$ a multiple
of $1/3$, $\tau_u$ admits only two informative values; we report both,
together with $\tau_\rho \in \{0.2, 0.3, 0.4, 0.5, 0.6\}$
(Tables~\ref{tab:a2_rho_sweep} and~\ref{tab:a2_c2_sweep};
Fig.~\ref{fig:a2_rho_sweep}). At the reported setting the recomputed
membership is identical to the released flags. Mean C3 Support Gain
weakens as $\tau_\rho$ loosens---strictly on NExT-GQA ($+.130 \rightarrow
+.100$) and only weakly, with one non-monotone step, on QVH-ME
($+.216 \rightarrow +.205$)---as expected, since a looser $\tau_\rho$
admits more redundant questions and moves C3 toward C2. In every setting,
however, C3 remains above the C2 value ($+.032$ / $+.161$), so the
reported C2$\rightarrow$C3 increase does not depend on the cut. QVH-ME has
the lower median $\rho$ and the larger C3 share in every setting. Raising
$\tau_u$ to $2/3$ reduces C3 to 107 (NExT-GQA) and 130 (QVH-ME) questions
and preserves both the increase and the gap between benchmarks; the
NExT-GQA cell is small and should be read with that caveat. The positive
control $\SGgt$ on C3 stays positive throughout, and the per-model
ordering is stable: Spearman correlation against the reported setting is
$.90$--$1.00$ on NExT-GQA and $1.00$ on QVH-ME across the $\tau_\rho$ sweep,
and $1.00$ on both at $\tau_u = 2/3$.

\begin{table}[t]
\centering
\scriptsize
\setlength{\tabcolsep}{3pt}
\begin{tabular}{l rrrr rrrr}
\toprule
& \multicolumn{4}{c}{NExT-GQA} & \multicolumn{4}{c}{QVH-ME} \\
\cmidrule(lr){2-5}\cmidrule(lr){6-9}
$\tau_{\rho}$ & $N_{\text{C3}}$ & med.\ $\rho$ & SG & SG$_{\text{gt}}$ & $N_{\text{C3}}$ & med.\ $\rho$ & SG & SG$_{\text{gt}}$ \\
\midrule
$0.2$ & 175 & .000 & $+0.130$ & $+0.217$ & 187 & .000 & $+0.216$ & $+0.347$ \\
$0.3$ & 195 & .000 & $+0.128$ & $+0.223$ & 205 & .000 & $+0.218$ & $+0.343$ \\
$0.4$\,$^{\ast}$ & 248 & .133 & $+0.124$ & $+0.210$ & 241 & .000 & $+0.212$ & $+0.332$ \\
$0.5$ & 282 & .200 & $+0.115$ & $+0.199$ & 255 & .067 & $+0.211$ & $+0.327$ \\
$0.6$ & 361 & .300 & $+0.100$ & $+0.178$ & 301 & .133 & $+0.205$ & $+0.313$ \\
\bottomrule
\end{tabular}
\caption{C3 threshold sweep ($\tau_{\rho}$), with $\tau_u$ fixed at $1/3$. $N_{\text{C3}}$, median $\rho$ on C3, model-mean Support Gain on C3 and the positive control SG$_{\text{gt}}$ on C3. $^{\ast}$Reported setting.}
\label{tab:a2_rho_sweep}
\end{table}

\begin{table}[t]
\centering
\scriptsize
\setlength{\tabcolsep}{3pt}
\begin{tabular}{l rrrr rrrr}
\toprule
& \multicolumn{4}{c}{NExT-GQA} & \multicolumn{4}{c}{QVH-ME} \\
\cmidrule(lr){2-5}\cmidrule(lr){6-9}
$\tau_{u}$ & $N_{\text{C3}}$ & med.\ $\rho$ & SG & SG$_{\text{gt}}$ & $N_{\text{C3}}$ & med.\ $\rho$ & SG & SG$_{\text{gt}}$ \\
\midrule
$1/3$\,$^{\ast}$ & 248 & .133 & $+0.124$ & $+0.210$ & 241 & .000 & $+0.212$ & $+0.332$ \\
$2/3$ & 107 & .200 & $+0.190$ & $+0.299$ & 130 & .100 & $+0.255$ & $+0.393$ \\
\bottomrule
\end{tabular}
\caption{C2 threshold sweep ($\tau_u$), with $\tau_{\rho}$ fixed at $0.4$. Because three reference models give $u-b\in\{0,1/3,2/3,1\}$, $\tau_u$ has only these two informative settings. $^{\ast}$Reported setting.}
\label{tab:a2_c2_sweep}
\end{table}

\section{Reproducibility}
\label{supp:repro}

This section records the dataset provenance and implementation details
needed to reproduce the evaluation subsets and behavioral interventions
used in the main paper.

\paragraph{Missing and invalid outputs.}
A small number of questions are dropped for a model when a re-query does
not yield a parseable option. Support Gain is computed over the questions
completed by that model; the corresponding per-model sample counts are
released with the outputs
(\url{https://github.com/KyungGyu-Lee/grounding-is-not-evidence}), from
which every table and figure can be regenerated without re-running any
model. C1--C3 membership flags are released directly
rather than recomputed from the thresholds at evaluation time.
Random-control construction is detailed in Sec.~\ref{supp:sampling}.

\subsection{Evaluation Provenance}
\label{supp:provenance}

\paragraph{NExT-GQA evaluation subset.}
The NExT-GQA experiments use a fixed 2,268-question subset of the
validation split. Table~\ref{tab:s_provenance} makes the selection
explicit. The starting validation split contains 3,358 questions.
Thirty-four questions are removed because their source videos are
unavailable; the remaining STRICT quality filter retains a single annotated
span, evidence coverage between 0.05 and 0.50, and video duration between
8 and 120 seconds. The resulting 2,268 questions from 526 unique videos
form the evaluation set used throughout the paper.

\begin{table}[t]
  \centering
  \small
  \begin{tabular}{lrr}
    \toprule
    Filtering step & Removed & Remaining \\
    \midrule
    NExT-GQA validation split      & --    & 3,358 \\
    + annotated span and duration  & 0     & 3,358 \\
    + source video available       & 34    & 3,324 \\
    + answer among five choices    & 0     & 3,324 \\
    + STRICT quality filter        & 1,056 & \textbf{2,268} \\
    \bottomrule
  \end{tabular}
  \caption{Provenance of the NExT-GQA evaluation subset. The STRICT filter
  requires one annotated span, coverage in $[0.05, 0.50]$, and video
  duration in $[8, 120]$ seconds.}
  \label{tab:s_provenance}
\end{table}

\paragraph{QVH-ME source hierarchy.}
QVH-ME contains 763 questions from 751 QVHighlights clips, which originate
from 384 unique source videos. This distinction is useful because several
150-second clips can originate from the same source video.

\subsection{QVH-ME Dataset Details}
\label{supp:dataset}

\paragraph{Released structure.}
The released benchmark separates the source clip identifier from the
generated QA fields and carries the temporal and measurability metadata
required to reproduce the reported subsets. Table~\ref{tab:s_fields}
summarizes the principal fields.

\begin{table}[t]
  \centering
  \small
  \begin{tabular}{ll}
    \toprule
    Field & Description \\
    \midrule
    \texttt{video\_id}               & QVHighlights clip identifier \\
    \texttt{question}                & verified multiple-choice question \\
    \texttt{a0}--\texttt{a4}         & five answer choices \\
    \texttt{answer\_id}              & labeled answer index \\
    \texttt{question\_type}          & causal or temporal \\
    \texttt{gt\_start}, \texttt{gt\_end} & annotated interval $\Egt$ \\
    \texttt{duration}                & clip duration \\
    $b, u, r$                        & reference-model baselines \\
    $\rho$                           & temporal redundancy \\
    C1, C2, C3                       & measurability membership flags \\
    \bottomrule
  \end{tabular}
  \caption{Principal fields released for each QVH-ME question.}
  \label{tab:s_fields}
\end{table}

Representative released items, shown together with their reference-model
responses and measurability flags, are given in Sec.~\ref{supp:examples}.

\section{QVH-ME Generation Prompts}
\label{supp:prompts}

QVH-ME was generated with a two-stage \texttt{gemini-3.1-pro-preview}
pipeline using temperature 0.3 and JSON output. No system prompt was used
in either stage. Stage 1 receives only text---the human caption, clip
duration, and annotated interval---and generates a question, its labeled
answer, and a causal/temporal type. Stage 2 receives the Stage 1 output,
the same human caption, and the annotated video segment at 2\,fps, and
generates four distractors. The annotated timestamps are supplied as video
offsets in Stage 2 rather than as text.

\paragraph{Stage 1: question and answer.}
The exact user prompt is:
\begin{Verbatim}[fontsize=\footnotesize]
   Video duration:  {dur}s
   Target segment:  [{s}, {e}] ({L}s)
   Target caption:  "{caption}"

   For this target segment:
   1.  Generate ONE question that can ONLY
   be answered by watching this scene.  The
   question must be written in English.
   2.  Question type:  choose exactly one of
   causal (why/how) or temporal (when / what
   happens first).
   3.  Provide the single correct answer to
   the question.  Derive it from the
   caption.  Written in English, matching
   the style of a multiple-choice option.
   Response format (JSON only, no other
   text):
   {"question": "...", "answer_text":
   "...", "question_type": "causal" or
   "temporal"}
\end{Verbatim}

Stage 1 produces one question, one labeled answer, and its type. The four
distractors are generated only in Stage 2, after the annotated video
segment is provided.

\paragraph{Stage 2: distractors.}
The exact user prompt is:
\begin{Verbatim}[fontsize=\footnotesize]
   Target caption: "{caption}"
   Question: {question}
   Correct answer: {answer}

   The video segment provided is the target
   segment.

   Generate four distractor options for this
   question.

   Requirements:
   - Each distractor must be something that
   could plausibly happen in THIS setting,
   with the same people and objects.
   - Each distractor must NOT actually occur
   anywhere in this video segment.  You can
   see the segment; verify this.
   - Do not use actions or objects from a
   different scene or setting.  A viewer who
   sees a random other part of this video,
   but not this segment, must NOT be able to
   eliminate any distractor.
   - The distractors must not overlap with
   one another or with the correct answer.
   - Match the correct answer in length,
   specificity, and level of detail.  If the
   correct answer is short and general, the
   distractors must also be short and
   general.  Do not make distractors more
   specific than the correct answer.
   - If you cannot produce four distractors
   meeting these conditions, output {"skip":
   true, "reason": "..."}.

   Output (JSON only, no other text):
   {"distractors": ["...", "...", "...",
   "..."]}
\end{Verbatim}

The labeled answer and four distractors are assembled into five choices and
shuffled deterministically with a per-question seed derived from the query
identifier. Empty or unparseable responses are marked as failures, and
Stage 2 outputs are accepted only when exactly four distractors are
returned.

\section{Evaluation Query Templates}
\label{supp:templates}

\paragraph{Answer queries and re-queries.}
The same multiple-choice task is used to obtain the full-video response and
to re-query the model on predicted, random, annotated, and
annotation-matched random windows. The comparison therefore changes the
video input rather than the question or answer choices. The default prompt
is:
\begin{Verbatim}[fontsize=\footnotesize]
   Question: {question}
   Options:
   (A) {a0}
   (B) {a1}
   (C) {a2}
   (D) {a3}
   (E) {a4}
   Answer with the letter only.
\end{Verbatim}

The reference $\afull$ is the evaluated model's own full-video response,
not the ground-truth answer. Outputs are parsed from A--E labels and, if
needed, an explicit answer/option expression or a matching choice string.
A parse failure is recorded as invalid and is not retried. Decoding is
greedy for all evaluated models.

Some model-native wrappers introduce small formatting differences while
preserving the same five-choice task. VideoMind uses the instruction
``Please only give the best option.'' and primes the decoder with ``Best
Option: (''; VTimeLLM prepends a \texttt{<video>} sentinel; InternVL
prepends frame-image markers; Grounded-VideoLLM prepends its image token;
and TimeChat places the common prompt under its system message and primes
the decoder with ``The answer is (''. The canonical GroundVTS path uses the
common prompt. VideoChat-R1's answer is read from its \texttt{<answer>}
span after discarding the \texttt{<think>} span.

\paragraph{Frame sampling and window presentation.}
Each model is run through its native video interface, so the number of
frames and the way a window reaches the model differ across models.
Qwen2.5-VL, GroundVTS, and VideoChat-R1 decode the clip at 2\,fps, clipped
to 4--128 frames, and receive a window as the subset of that frame grid
falling inside it; the processor is given the effective sampling rate
$\mathrm{fps}_{\mathrm{eff}} = N_{\mathrm{frames}}/T$ so that its temporal
grid matches real seconds. The remaining models sample a fixed frame budget
from whatever file they are given (Grounded-VideoLLM 96 frames; VideoMind 32
for answering and 100 for grounding; VTimeLLM 100 frames as CLIP features;
TimeChat 96), so a window is cut from the clip (with ffmpeg for VTimeLLM
and TimeChat; through native clip-range arguments for Grounded-VideoLLM and
VideoMind) and re-sampled at that budget. These models therefore see a window at a higher frame density than
the full video, whereas the first group sees it at the same density. The
masking control in Sec.~\ref{supp:analyses} holds frame count and positions
fixed for Qwen2.5-VL only. The reference models use their default sampling
(InternVL2.5 8 frames; VideoLLaMA2 its repository default). The no-video
condition behind $\Ret{none}$ is likewise realized per model: all-zero
frames or zeroed pixel tensors for Qwen2.5-VL, GroundVTS, VideoChat-R1,
Grounded-VideoLLM, and VTimeLLM; a synthetic black video for TimeChat; and a
0.2\,s sliver of the clip for VideoMind, whose native interface does not
support a clean text-only video query.

\paragraph{Independent grounding query.}
The answer and grounding queries are separate. Although the adapter API
passes the predicted answer for interface compatibility, every canonical
grounding adapter ignores it: no grounding prompt contains $\afull$, the
predicted answer text, or the multiple-choice options. The common
question-conditioned task core is:
\begin{Verbatim}[fontsize=\footnotesize]
   Identify the single continuous time
   segment in the video that contains the
   visual evidence needed to answer the
   question.
   Question: {question}
\end{Verbatim}

\begin{table}[t]
  \centering
  \scriptsize
  \setlength{\tabcolsep}{4pt}
  \begin{tabular}{llp{0.20\linewidth}}
    \toprule
    Model & Native output & Conversion \\
    \midrule
    Qwen2.5-VL        & \texttt{start=X.X, end=Y.Y}      & seconds \\
    VideoMind         & regression span                  & normalized $\times T$ \\
    Grounded-VideoLLM & \texttt{<0>}--\texttt{<299>}     & $Tt/300$ \\
    GroundVTS         & \texttt{X to Y seconds}          & seconds \\
    VTimeLLM          & \texttt{from X to Y}, 0--99      & $Tt/100$ \\
    VideoChat-R1      & \texttt{<answer>X to Y</answer>} & seconds \\
    TimeChat          & \texttt{X - Y seconds}           & seconds \\
    \bottomrule
  \end{tabular}
  \caption{Model-specific grounding output interfaces and conversion to
  seconds. All canonical grounding queries are question-conditioned only:
  neither the model's full-video response nor the answer choices are
  included.}
  \label{tab:s_grounding}
\end{table}

\paragraph{Model-specific grounding templates.}
Native output formats and their conversion to seconds are listed in
Table~\ref{tab:s_grounding}. For Qwen2.5-VL, the shared question core is
followed by ``The video is
\{duration\} seconds long. Return exactly one segment in absolute seconds.
Format only: \texttt{start=X.X, end=Y.Y}.'' GroundVTS uses the same core
and duration anchor but requests ``\texttt{X to Y seconds}.'' VideoChat-R1
uses the same core and duration anchor and requests the interval inside
\texttt{<answer></answer>} tags. TimeChat requests
``\texttt{start - end seconds}'' using its native chat interface.
Grounded-VideoLLM prepends its image token and
\texttt{<timestamp\_grounding>} and decodes 300 discrete temporal tokens.
VTimeLLM prepends \texttt{<video>}, asks ``During which frames does this
evidence appear?'', and interprets returned 0--99 indices relative to video
duration. VideoMind is the one model that does not use the shared task
core: its grounder receives the question through the grounding prompt of
its own repository, and the span is read from its native regression head
rather than from generated timestamp text. As for the other models, neither
the answer nor the options are part of this query.

\paragraph{Interval parsing.}
Parsed intervals are clamped to $[0, T]$ and reversed bounds are swapped
for every model. When the requested format is not found, Qwen2.5-VL and
VideoChat-R1 fall back to a free-form ``X to Y'' expression, and GroundVTS
to the first two numbers in the response; Grounded-VideoLLM requires at
least two temporal tokens and VideoMind a non-empty regression output.
A response that still yields no interval is scored as not retained for
that question. The shared post-processing that reduces multi-span outputs
to the longest span and flags very short ($<0.5$\,s) or near-full
($>95\%$ of $T$) intervals is applied to GroundVTS, Grounded-VideoLLM, and
VideoMind, and in its regex form to Qwen2.5-VL and VideoChat-R1; VTimeLLM
and TimeChat are clamped directly and carry no length flags.

\section{Random-Control Sampling}
\label{supp:sampling}

\paragraph{Why the two controls use different matched lengths.}
The annotation-matched and prediction-matched random windows answer
different questions. The reference baseline $r$ and the positive control
characterize question-level measurability relative to the annotated
evidence, so their random windows match $|\Egt|$. Support Gain instead
tests whether the evaluated model's own prediction supplies distinctive
support, so its random windows match $|\Ehat|$. Matching each control to
the interval it is compared against keeps window duration from being the
source of the contrast.

Both controls use five deterministic draws (Table~\ref{tab:s_controls}).
For requested length $\ell$,
the start is sampled uniformly from $[0, T - \ell]$. Candidates are
rejection-sampled for at most 100 attempts and accepted when their IoP
overlap with every forbidden region is below .2. If none meets the
threshold, the lowest-overlap candidate encountered is retained; a
whole-video window is used when $\ell \geq T$.

\begin{table}[t]
  \centering
  \scriptsize
  \setlength{\tabcolsep}{4pt}
  \begin{tabular}{llll}
    \toprule
    Control & Length & Forbidden region(s) & Used for \\
    \midrule
    Prediction-matched & $|\Ehat|$ & $\Ehat$ and $\Egt$ & $\Ret{rand}$, SG \\
    Annotation-matched & $|\Egt|$  & $\Egt$             & $r$, $\SGgt$ \\
    \bottomrule
  \end{tabular}
  \caption{Random-control construction. The two controls use different
  matched lengths because they serve prediction-level and question-level
  comparisons, respectively.}
  \label{tab:s_controls}
\end{table}

\paragraph{Fallback frequency.}
Table~\ref{tab:s_fallback} quantifies cases in which 100 rejection attempts
do not find a candidate below the .2 overlap threshold and the
lowest-overlap candidate is retained. Prediction-matched fallbacks are
pooled over evaluated grounders because $|\Ehat|$ and the rejection
constraint are model-specific. Annotation-matched controls are shared
across models.

\begin{table}[t]
  \centering
  \scriptsize
  \setlength{\tabcolsep}{4pt}
  \begin{tabular}{llrr}
    \toprule
    Control & Dataset & Draw fallback & Item fallback$^{a}$ \\
    \midrule
    Prediction-matched & NExT-GQA & 9.98\% & 10.11\% \\
                       & QVH-ME   & 3.16\% & 3.26\% \\
    Annotation-matched & NExT-GQA & 1.26\% & 1.31\% \\
                       & QVH-ME   & 0.00\% & 0.00\% \\
    \bottomrule
  \end{tabular}
  \caption{Random-control fallback frequency. $^{a}$For prediction-matched
  controls, an item is a model--question pair; for annotation-matched
  controls, it is a question. Item fallback denotes at least one fallback
  among five draws.}
  \label{tab:s_fallback}
\end{table}

The prediction-matched control is therefore model-specific in placement as
well as duration, whereas the annotation-matched control used for the
positive control and reference baselines is shared across models. The two
controls remain distinct throughout the analysis.

\begin{figure*}[t]
  \centering
  \includegraphics[width=\textwidth]{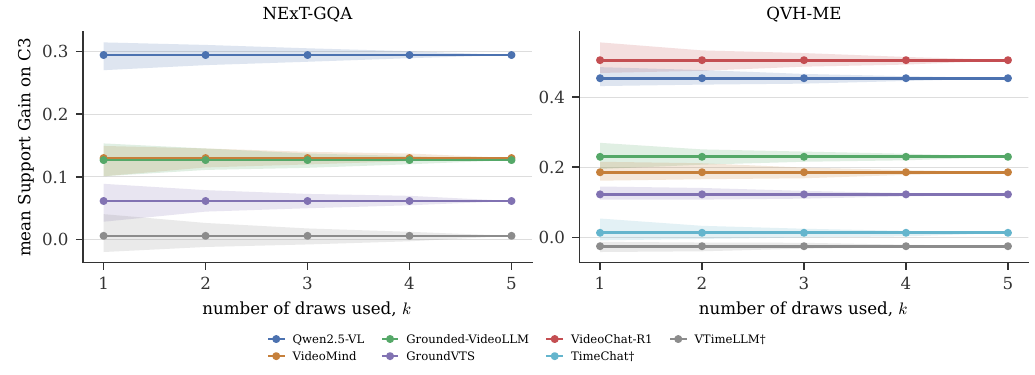}
  \caption{Draw subsampling on C3. Mean Support Gain over all subsets of
  $k$ of the five random draws (line) with the min--max range across subsets
  (shading). The mean is identical at every $k$ by construction; the range
  narrows with $k$.}
  \label{fig:a3_draw_subsampling}
\end{figure*}

\paragraph{Number of random draws.}
Each question is paired with five length-matched random windows. Treating
the five as an unordered set, we recompute Support Gain using every subset
of size $k$ (Table~\ref{tab:a3_draw_subsampling};
Fig.~\ref{fig:a3_draw_subsampling}). Averaging over all subsets returns the
five-draw value exactly at any $k$, since each draw enters equally many
subsets, so we report the spread instead. On C3 the max--min spread across
subsets falls from .055 at $k = 1$ to .025 at $k = 3$, and the most
extreme individual three-draw subset differs from the reported five-draw
value by at most .020. Resampling the draws with replacement while holding
the question set fixed yields a 95\% interval $0.27\times$ the width of
the item-level interval on average (range $0.22$--$0.31\times$; a
conservative variant that applies one resampled slot multiset to all
questions gives $0.29\times$). On average 58.9\% of C3 questions have all
five draws in agreement, so most questions contribute no within-question
draw variance. The positive control shows the same pattern (three-draw
spread at most .043). These subsets are drawn from the same five stored
windows, so they quantify the stability of the reported estimate under
fewer draws rather than what additional windows would show.

\begin{table*}[t]
\centering
\scriptsize
\setlength{\tabcolsep}{3pt}
\begin{tabular}{l ccccc}
\toprule
Model & $k{=}1$ & $k{=}2$ & $k{=}3$ & $k{=}4$ & $k{=}5$ \\
\midrule
\multicolumn{6}{l}{\textit{NExT-GQA}} \\
Qwen2.5-VL & $+0.294$\,\tiny[+.270,+.315] & $+0.294$\,\tiny[+.278,+.310] & $+0.294$\,\tiny[+.284,+.305] & $+0.294$\,\tiny[+.289,+.300] & $+0.294$ \\
VideoMind & $+0.130$\,\tiny[+.101,+.149] & $+0.130$\,\tiny[+.115,+.145] & $+0.130$\,\tiny[+.120,+.140] & $+0.130$\,\tiny[+.125,+.137] & $+0.130$ \\
Grounded-VideoLLM & $+0.127$\,\tiny[+.101,+.153] & $+0.127$\,\tiny[+.111,+.145] & $+0.127$\,\tiny[+.114,+.137] & $+0.127$\,\tiny[+.120,+.133] & $+0.127$ \\
GroundVTS & $+0.061$\,\tiny[+.028,+.089] & $+0.061$\,\tiny[+.044,+.079] & $+0.061$\,\tiny[+.050,+.073] & $+0.061$\,\tiny[+.054,+.070] & $+0.061$ \\
VTimeLLM$^{\dagger}$ & $+0.006$\,\tiny[-.020,+.040] & $+0.006$\,\tiny[-.012,+.026] & $+0.006$\,\tiny[-.008,+.017] & $+0.006$\,\tiny[-.003,+.012] & $+0.006$ \\
\midrule
\multicolumn{6}{l}{\textit{QVH-ME}} \\
VideoChat-R1 & $+0.505$\,\tiny[+.469,+.556] & $+0.505$\,\tiny[+.475,+.533] & $+0.505$\,\tiny[+.487,+.526] & $+0.505$\,\tiny[+.493,+.515] & $+0.505$ \\
Qwen2.5-VL & $+0.454$\,\tiny[+.432,+.485] & $+0.454$\,\tiny[+.436,+.477] & $+0.454$\,\tiny[+.438,+.466] & $+0.454$\,\tiny[+.446,+.460] & $+0.454$ \\
Grounded-VideoLLM & $+0.230$\,\tiny[+.195,+.270] & $+0.230$\,\tiny[+.207,+.251] & $+0.230$\,\tiny[+.216,+.245] & $+0.230$\,\tiny[+.220,+.239] & $+0.230$ \\
VideoMind & $+0.186$\,\tiny[+.162,+.216] & $+0.186$\,\tiny[+.166,+.212] & $+0.186$\,\tiny[+.169,+.199] & $+0.186$\,\tiny[+.178,+.192] & $+0.186$ \\
GroundVTS & $+0.123$\,\tiny[+.108,+.145] & $+0.123$\,\tiny[+.108,+.141] & $+0.123$\,\tiny[+.111,+.133] & $+0.123$\,\tiny[+.117,+.127] & $+0.123$ \\
TimeChat$^{\dagger}$ & $+0.013$\,\tiny[-.008,+.054] & $+0.013$\,\tiny[-.004,+.033] & $+0.013$\,\tiny[+.000,+.025] & $+0.013$\,\tiny[+.003,+.019] & $+0.013$ \\
VTimeLLM$^{\dagger}$ & $-0.025$\,\tiny[-.041,-.012] & $-0.025$\,\tiny[-.039,-.015] & $-0.025$\,\tiny[-.032,-.015] & $-0.025$\,\tiny[-.028,-.021] & $-0.025$ \\
\bottomrule
\end{tabular}
\caption{Draw subsampling on C3. Mean Support Gain when only $k$ of the five random draws are used, over \emph{all} $\binom{5}{k}$ subsets (min--max in brackets); $k{=}5$ is the reported value. Draw slots are treated as unordered, so every entry is invariant to permuting them. $^{\dagger}$The positive-control interval does not lie above zero (reported, not interpreted).}
\label{tab:a3_draw_subsampling}
\end{table*}

\section{Representative QVH-ME Examples}
\label{supp:examples}

\begin{figure*}[p]
  \centering
  \includegraphics[width=\textwidth]{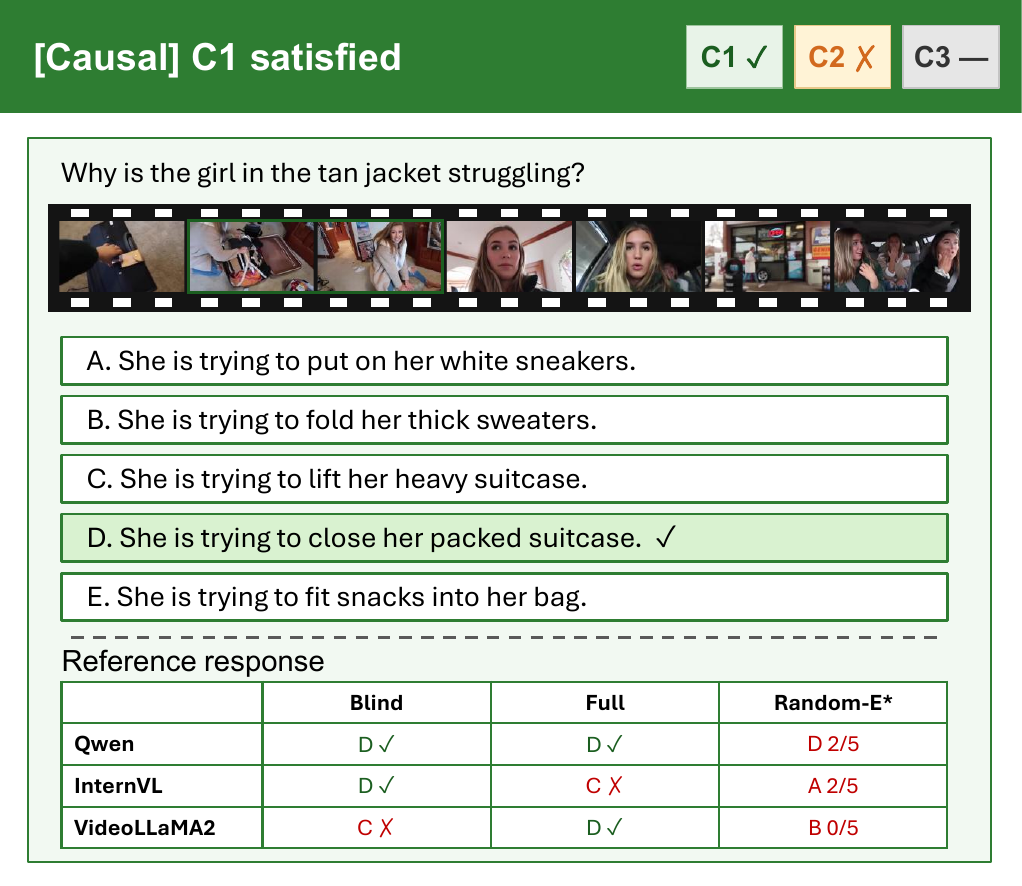}
  \caption{Causal example satisfying C1 only. Two of the three reference
  models already answer correctly without the video, and the full video
  does not increase the number of correct reference models, so $u - b = 0$
  and C2 is not satisfied. Because $\rho$ is defined only on C2 questions,
  no evidence-specificity value is assigned.}
  \label{fig:s_causal_c1}
\end{figure*}

\begin{figure*}[p]
  \centering
  \includegraphics[width=\textwidth]{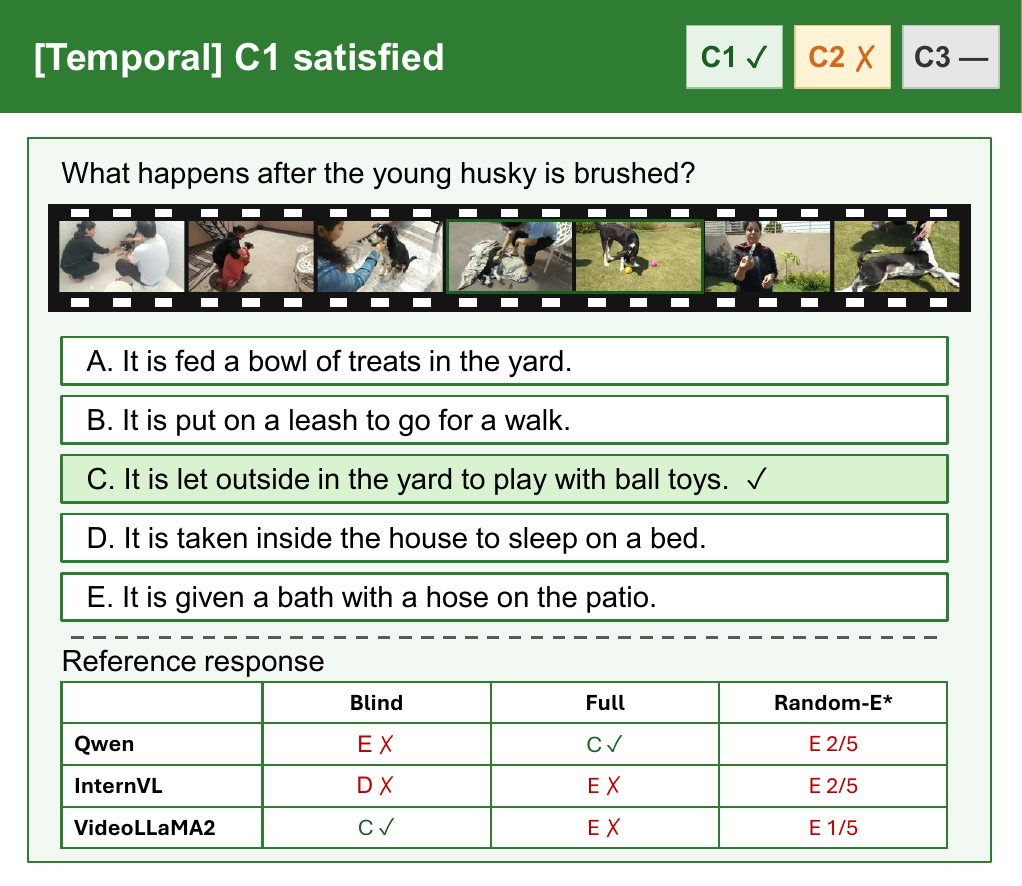}
  \caption{Temporal example satisfying C1 only. The number of correct
  reference models is unchanged between the blind and full-video
  interventions, so C2 is not satisfied. The correct model differs between
  the two conditions, which a count-based comparison of $b$ and $u$ does
  not distinguish.}
  \label{fig:s_temporal_c1}
\end{figure*}

\begin{figure*}[p]
  \centering
  \includegraphics[width=\textwidth]{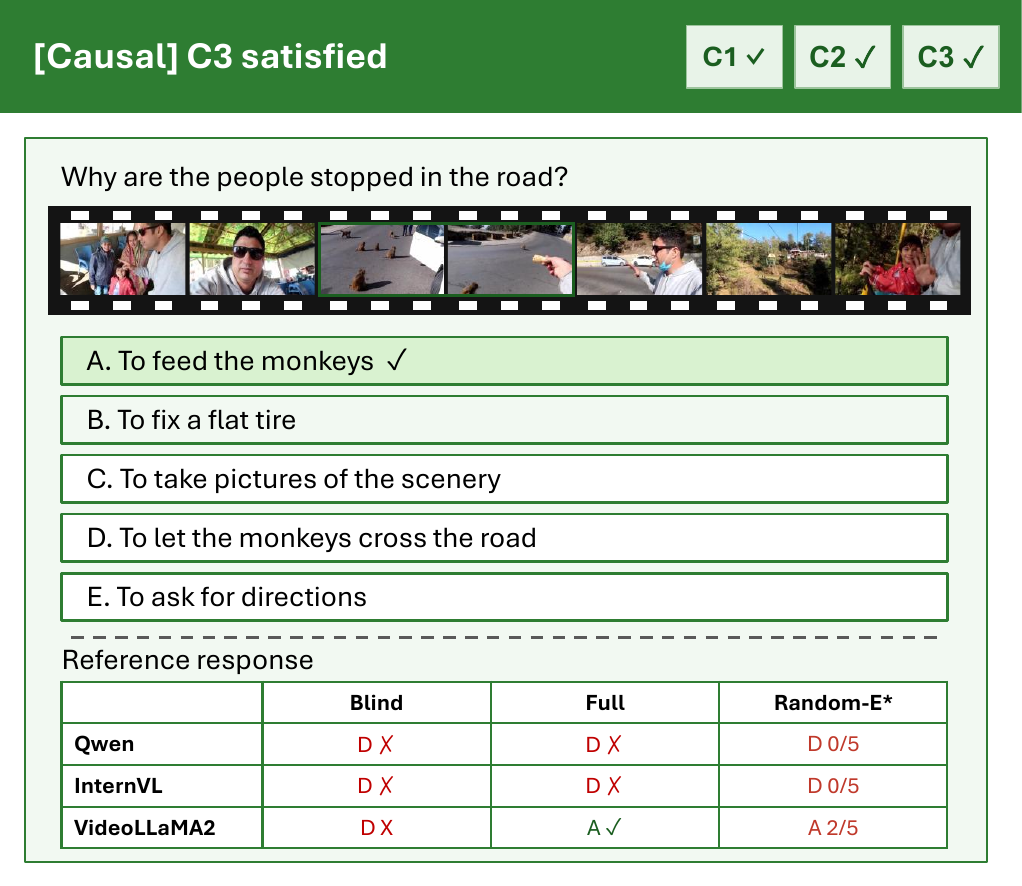}
  \caption{Causal example satisfying all three conditions. No reference
  model answers correctly without the video, the full video makes one
  reference model correct, and the annotation-matched random windows
  recover only part of that gain, yielding $\rho = 0.40$, exactly at the
  C3 threshold.}
  \label{fig:s_causal_c3}
\end{figure*}

\begin{figure*}[p]
  \centering
  \includegraphics[width=\textwidth]{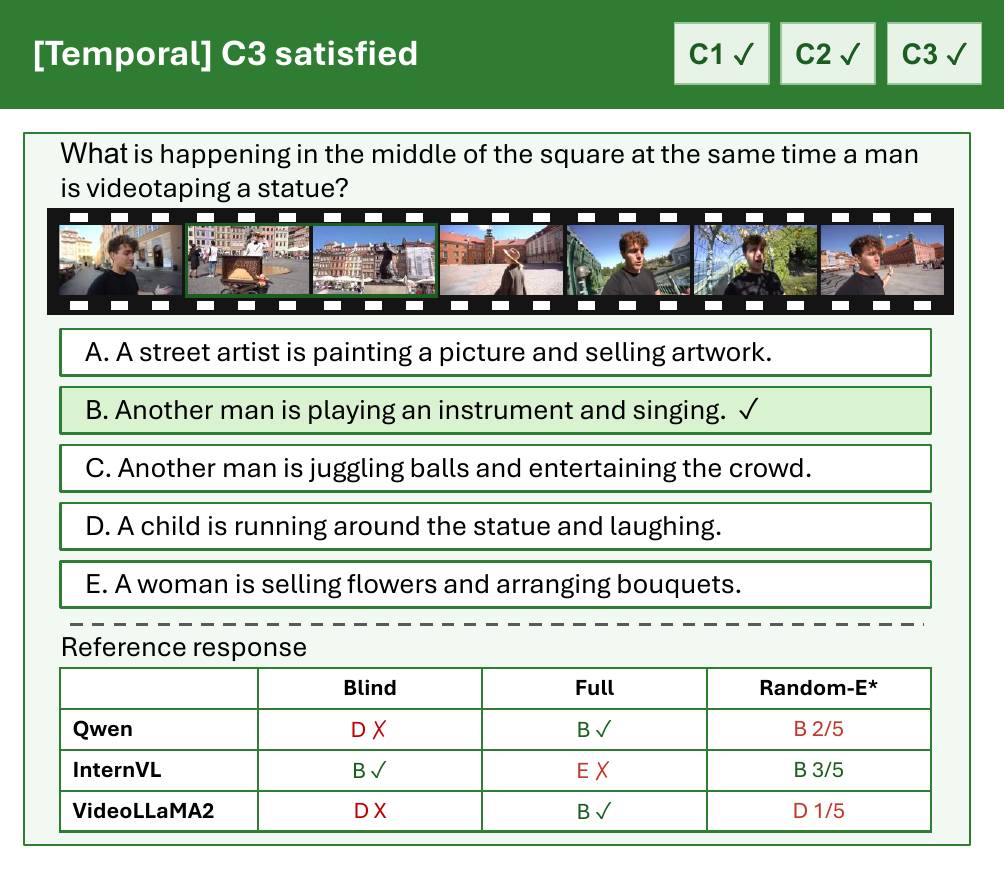}
  \caption{Temporal example satisfying all three conditions. Several
  annotation-matched random windows yield correct responses, yet C3 is
  still satisfied. Evidence specificity is evaluated through
  $\rho = (r - b)/(u - b)$, which normalizes the random-window gain over
  blind performance by the full-video gain, so raw random-window
  correctness alone does not determine membership.}
  \label{fig:s_temporal_c3}
\end{figure*}

QVH-ME contains 309 causal questions (40.5\%) and 454 temporal questions
(59.5\%). We show representative examples from both question types across
two measurability regimes
(Figures~\ref{fig:s_causal_c1}--\ref{fig:s_temporal_c3}): questions that satisfy C1 only and questions
that satisfy all three conditions (C1--C3). Each panel shows the released
multiple-choice question, its five answer choices with the labeled answer
marked, representative frames sampled across the clip, and the responses
of the three reference models under blind, full-video, and
annotation-matched random-window interventions. In the blind and
full-video columns, the displayed answer and its color indicate whether
that response is correct. The Random-$\Egt$ column reports a representative
answer together with the number of correct responses among the five
deterministic random-window draws. Colors in this column indicate raw
answer correctness and should not be interpreted as C3 membership. The
header badges summarize membership in C1, C2, and C3 as defined in Sec.~4
of the main paper; a dash indicates that a condition is undefined because
an earlier condition is not satisfied. In particular, C3 is determined by
normalized random-window support,
\begin{equation*}
  \rho = \frac{r - b}{u - b},
\end{equation*}
rather than by the correctness of any individual random-window response.
Thus, a reference model may answer some annotation-matched random windows
correctly even for a question that satisfies C3.

